\documentclass[10pt,twocolumn,letterpaper]{article}

\usepackage[pagenumbers]{cvpr} 

\makeatletter
\@ifpackageloaded{lineno}{%
  \IfFormatAtLeastTF{2025-06-01}{%
    \RemoveFromHook{build/column/before}[lineno]
    \AddToHook{build/column/after}[geobanana-lineno]{%
      \setbox\@outputbox\vbox{%
        \boxmaxdepth\@maxdepth
        \protected@write\@auxout{}{%
          \string\def\string\@LN@column{\if@firstcolumn1\else2\fi}%
        }%
        \box\@outputbox
      }%
    }%
  }{}%
}{}
\makeatother

\usepackage{microtype}
\usepackage{multirow}
\usepackage{colortbl}

\definecolor{auxgray}{gray}{0.92}

\definecolor{cvprblue}{rgb}{0.21,0.49,0.74}
\usepackage[pagebackref,breaklinks,colorlinks,allcolors=cvprblue]{hyperref}

\def\confName{CVPR}
\def\confYear{2027}

\title{GeoBanana: Unified Generative Learning for Remote Sensing Perception}

\author{Ruizhe Ou \qquad Yong Li \qquad Jiapeng Li \qquad Fan Zhang\textsuperscript{*}\\
Peking University \qquad {\small \textsuperscript{*}Corresponding author.}
}

\begin{document}
\maketitle
\begin{abstract}
Remote sensing perception spans individual objects, extended land-cover regions, continuous geometry, and spatial localization. Unifying these predictions offers an opportunity for annotations at different spatial granularities to jointly train a common predictor and for feedback on its outputs to guide further learning. Realizing this requires a shared representation that preserves task-relevant spatial information and connects supervision with output-level evaluation. We introduce \textbf{GeoBanana}, a unified generative learning framework that brings these elements together through text and image generation. We construct the \textbf{GeoBanana Corpus}, converting annotations from 16 public sources into 195{,}968 instruction--response requests across nine tasks while preserving spatial detail, referring context, and instance identity. Joint supervised fine-tuning (SFT) adapts a pretrained generator to these tasks. To extend this shared learning process to output-level feedback, we apply category-level reinforcement learning to generated semantic maps. The resulting model achieves 69.96\% mIoU on UAVid and 77.62\% on VDD, exceeding its SFT initialization by 2.01 and 6.77 percentage points, respectively. Improvements across all four semantic segmentation datasets demonstrate an effective feedback-driven learning path within the unified framework. The supervised model also performs well on referring segmentation, relative depth estimation, and visual grounding.
\end{abstract}
    
    \section{Introduction}
\label{sec:intro}

\begin{figure}[t]
    \centering
    \includegraphics[width=\linewidth]{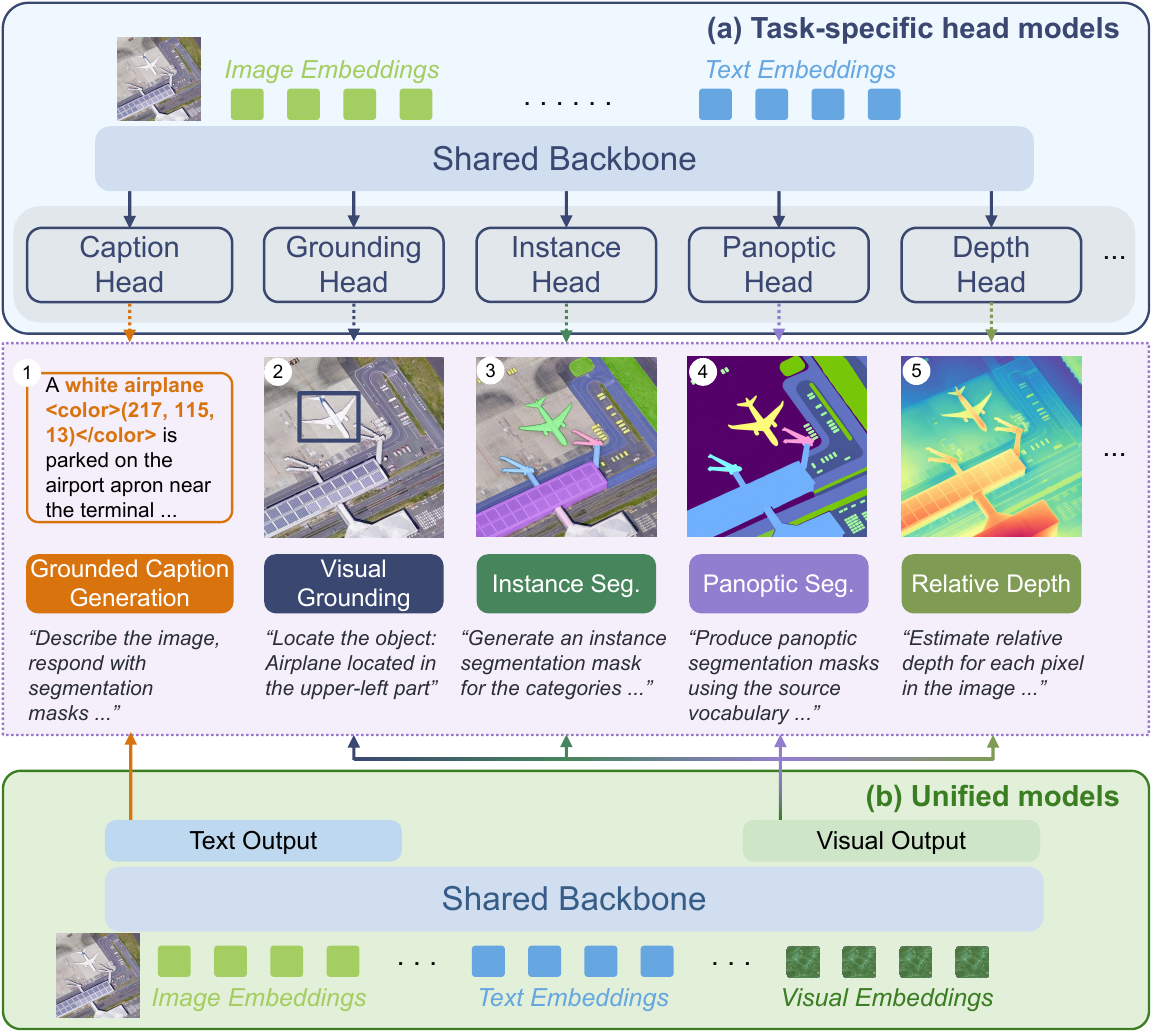}
    \caption{Task-specific versus unified generative modeling for remote sensing perception.  Both architectures share a backbone but differ in their output mechanisms. (a) Task-specific models use separate prediction heads and training objectives. (b) Unified generative models use shared text and image generation objectives.}
    \label{fig:architecture}
\end{figure}

Remote sensing perception is commonly organized around task-specific prediction and training. Existing multimodal approaches extend language-based prediction with dedicated mask decoders for pixel-level tasks such as referring segmentation~\cite{ouGeoPixMultimodalLarge2025,shabbirGeoPixelPixelGrounding2025,quenum2025lisat,niUniGeoSeg2026,li2025segearthr1}, leaving spatial outputs dependent on task-specific prediction mechanisms, as illustrated in Fig.~\ref{fig:architecture}(a). Bringing these outputs into a shared generation process, as illustrated in Fig.~\ref{fig:architecture}(b), would allow annotations at different spatial granularities to jointly train the same predictor and enable further refinement through reinforcement learning with output-level feedback.

Recent advances in general visual perception demonstrate that image generation can serve as a common interface for spatial predictions with different output structures~\cite{gabeurImageGeneratorsAre2026,hanVisionUnifiedMultimodal2026}. In remote sensing, these predictions span individual objects, extended land-cover regions, continuous geometry, and spatial localization, with supervision distributed across datasets at different spatial granularities and in different annotation formats~\cite{zamir2019isaid,wang2021loveda,kolbeinsson2024ddos,li2024vrsbench}. This calls for a learning framework that connects annotations across these granularities to a common text-and-image prediction process and incorporates feedback on the resulting spatial outputs.

To this end, we introduce \textbf{GeoBanana}, a unified generative learning framework that connects common representations, multi-task supervision, and output-level feedback for remote sensing perception. Given an image, an instruction, and optional point or box prompts, GeoBanana produces segmentation masks, depth maps, or grounding coordinates through an adapted text-and-image generator. Dense prediction tasks share the same image generation branch.

To unify supervision across tasks, we construct the GeoBanana Corpus by converting source annotations into instruction--response pairs with text and image targets. The corpus comprises 195{,}968 requests across nine tasks from 16 public remote sensing sources. Its construction preserves spatial detail, referring context, and instance identity within the generator's resolution and color-palette budgets. Joint supervised fine-tuning (SFT) trains the shared generator.

To realize output-level feedback, we apply image-level reinforcement learning (RL) to category-level segmentation. A semantic map jointly represents object categories and extended land-cover regions, providing a concrete setting for evaluating feedback on a complete, multi-category spatial prediction. We score generated maps by class-wise overlap with annotations under a fixed predicted legend and use these rewards to update the shared image generator.

We evaluate GeoBanana across nine tasks, covering five forms of segmentation, relative depth estimation, visual grounding, grounded caption generation, and visual grounded detection. The supervised model achieves 86.61\% mIoU on SIOR-T referring segmentation, 84.90\% Acc@0.5 on VRSBench visual grounding, and 49.53\% PQ on FineGrip panoptic segmentation. Category-level reinforcement learning improves mIoU by 1.32--6.77 percentage points across four semantic segmentation datasets. These results demonstrate multi-task perception through a common representation and effective learning from output-level feedback within the same generative framework.

We summarize our contributions as follows.
\begin{enumerate}
    \item We introduce \textbf{GeoBanana}, a unified generative framework that enables diverse remote sensing perception tasks through instruction-conditioned text and image generation within a single model.
    \item We construct the \textbf{GeoBanana Corpus}, organizing 195{,}968 requests across nine tasks in a common text-and-image representation for joint supervised learning.
    \item We demonstrate effective learning from task-level feedback within the shared generation mechanism through category-level RL, raising mIoU by 1.32--6.77 points across four semantic datasets.
\end{enumerate}

\section{Related Work}
\label{sec:related}

\begin{table*}[!t]
\centering
\caption{\textbf{GeoBanana-Corpus.} Source datasets, image preparation, and training requests across nine remote sensing tasks.
Source image counts cover all splits of each dataset release (scenes, frames, or released tiles). Annotation counts follow the units listed for each dataset.
\#Imgs. used counts distinct source images contributing to SFT. One source image may yield multiple requests across tasks, windows, or instance groups.
Ref., Int., Ins., Sem., and Pan. denote referring, interactive, instance, semantic, and panoptic segmentation. VG, GCG, and VGD denote visual grounding, grounded caption generation, and visual grounded detection. $^\dagger$ For marked datasets, annotation counts include only released labels; test labels are withheld, as are validation labels for DeepGlobe.}
\label{tab:corpus}
\scriptsize
\setlength{\tabcolsep}{3pt}
\resizebox{\textwidth}{!}{%
\begin{tabular}{@{}llrrrl rrrrrrrrrr@{}}
\toprule
 & \multicolumn{3}{c}{Full source dataset} & \multicolumn{2}{c}{SFT inputs} & \multicolumn{10}{c}{SFT requests by task} \\
\cmidrule(lr){2-4}\cmidrule(lr){5-6}\cmidrule(lr){7-16}
Dataset & Annotation unit & \#Imgs. & \#Ann. & \#Imgs. used & Preparation & Ref. & Int. & Ins. & Sem. & Pan. & Depth & VG & GCG & VGD & Total \\
\midrule
SIOR-T & referred instance & 9{,}047 & 18{,}749 & 4{,}051 & native $800^2$ & 4{,}040 & 4{,}040 & 3{,}974 & -- & -- & -- & -- & -- & 1{,}478 & 13{,}532 \\
NWPU-Refer & referring target & 15{,}003 & 49{,}800 & 8{,}640 & resize if $>$1024 & 7{,}375 & 8{,}640 & -- & -- & -- & -- & -- & -- & -- & 16{,}015 \\
RIS-LAD & image--text--mask triplet & 2{,}104 & 13{,}871 & 1{,}472 & resize $1080^2{\to}1024^2$ & 1{,}472 & 1{,}472 & -- & -- & -- & -- & -- & -- & -- & 2{,}944 \\
EarthReason & image mask & 5{,}434 & 5{,}434 & 2{,}364 & resize long edge 1024, pad & 2{,}364 & -- & -- & -- & -- & -- & -- & -- & -- & 2{,}364 \\
UAVid-RIS & region-mask reference & 7{,}035 & 7{,}035 & 2{,}884 & native $1024^2$ tiles & 2{,}884 & -- & -- & -- & -- & -- & -- & -- & -- & 2{,}884 \\
VDD-RIS & region-mask reference & 1{,}942 & 1{,}942 & 1{,}146 & native $1024^2$ tiles & 1{,}146 & -- & -- & -- & -- & -- & -- & -- & -- & 1{,}146 \\
iSAID & inst.\ mask (15 classes) & 2{,}806 & 471{,}438$^\dagger$ & 1{,}153 & crop $800^2$, step 600 & -- & -- & 14{,}418 & -- & -- & -- & -- & -- & -- & 14{,}418 \\
\midrule
DeepGlobe & semantic map (6 classes) & 1{,}146 & 803$^\dagger$ & 723 & crop $512^2$, step 512 & -- & -- & -- & 18{,}075 & -- & -- & -- & -- & -- & 18{,}075 \\
LoveDA & semantic map (7 classes) & 5{,}987 & 4{,}191$^\dagger$ & 2{,}263 & crop $512^2$, step 512 & -- & -- & -- & 9{,}025 & -- & -- & -- & -- & -- & 9{,}025 \\
UAVid & semantic map (8 classes) & 420 & 420 & 180 & crop $800^2$, step 600 & -- & -- & -- & 12{,}960 & -- & -- & -- & -- & -- & 12{,}960 \\
VDD & semantic map (7 classes) & 400 & 400 & 252 & crop $1024{\times}512$ & -- & -- & -- & 6{,}048 & -- & -- & -- & -- & -- & 6{,}048 \\
BSB & panoptic segment & 3{,}400 & 127{,}376 & 2{,}109 & native $512^2$ & -- & -- & -- & -- & 2{,}109 & -- & -- & -- & -- & 2{,}109 \\
FineGrip & panoptic segment & 2{,}649 & 19{,}653 & 901 & resize to $1024^2$ & -- & -- & -- & -- & 901 & -- & -- & -- & -- & 901 \\
\midrule
DDOS & depth map & 34{,}000 & 34{,}000 & 30{,}000 & crop $800^2$, step 600 & -- & -- & -- & -- & -- & 60{,}000 & -- & -- & -- & 60{,}000 \\
VRSBench & object reference & 29{,}614 & 52{,}472 & 12{,}846 & native & -- & -- & -- & -- & -- & -- & 23{,}261 & -- & -- & 23{,}261 \\
GeoPixelD & grounded phrase--region pair & 18{,}738 & 59{,}243 & 10{,}286 & native $800^2$ & -- & -- & -- & -- & -- & -- & -- & 10{,}286 & -- & 10{,}286 \\
\midrule
Total & & & & & & 19{,}281 & 14{,}152 & 18{,}392 & 46{,}108 & 3{,}010 & 60{,}000 & 23{,}261 & 10{,}286 & 1{,}478 & 195{,}968 \\
\bottomrule
\end{tabular}}
\end{table*}


\subsection{General Visual Perception Foundation Models}
Recent visual perception models support diverse spatial prediction tasks through shared frameworks, but differ in how they produce dense outputs. Decoder-based perception models use dedicated components to generate spatial predictions. SAM~3~\cite{carion2026sam3} predicts instance masks for concepts specified by text or image exemplars. WeVisOne-VL~\cite{liang2026wevisone} predicts points and boxes as tokens and uses a pixel decoder for masks and alpha mattes, while Xiaomi-Lens~\cite{fu2026xiaomilens} decodes region-specific latents into masks for referring segmentation and grounded reasoning. These models provide flexible spatial prediction but retain specialized components for dense outputs.

Generative perception models instead express dense predictions through image generation. Vision Banana~\cite{gabeurImageGeneratorsAre2026} represents segmentation, depth, and surface normals as RGB image targets. BAGEL~\cite{deng2025emerginga} combines autoregressive text generation with flow-based image generation, while SenseNova-Vision~\cite{hanVisionUnifiedMultimodal2026} adapts BAGEL to perception tasks through joint training on text, image, and mixed targets. Although these models reduce reliance on specialized prediction heads, dense predictions remain sensitive to output encoding and spatial consistency. These advances demonstrate the potential of unified generative perception while highlighting the importance of output encoding and spatial fidelity.



\subsection{Multimodal Understanding and Generation in Remote Sensing}



Remote sensing perception involves tasks with different output structures, which have traditionally been handled by separate models or task-specific prediction heads. Multimodal large language models (MLLMs) provide a flexible interface for language-guided remote sensing understanding. GeoChat~\cite{kuckrejaGeoChatGroundedLarge2024a} and SkyEyeGPT~\cite{zhanSkyEyeGPTUnifyingRemote2025} support image captioning, visual question answering, and visual grounding through textual responses and bounding-box coordinates. UUT~\cite{li2026unified} further extends multimodal understanding across satellite and street-view imagery through progressive tuning for cross-view spatial reasoning. GeoPixel~\cite{shabbirGeoPixelPixelGrounding2025}, LISAt~\cite{quenum2025lisat}, SegEarth-R1~\cite{li2025segearthr1}, and related methods~\cite{fan2026georeason,niUniGeoSeg2026,ouGeoPixMultimodalLarge2025} extend language-guided perception to pixel-level segmentation using dedicated mask decoders. These models expand the range of remote sensing perception tasks, although dense predictions typically still rely on specialized decoding mechanisms.

Alongside language-guided perception, recent studies explore unified remote sensing understanding and image generation. UniEarth~\cite{houUniEarthUnifiedFoundation2026} jointly models image understanding and synthesis, while Uni-RS~\cite{zhangUniRSSpatiallyFaithful2026} improves spatial consistency in text-to-image generation. These models unify remote sensing understanding and image generation, but primarily focus on generating remote sensing imagery rather than structured outputs for dense perception. In contrast, GeoBanana unifies text and image generation for remote sensing perception, supporting language responses and diverse spatial predictions, including bounding-box grounding, segmentation, and depth estimation.




\subsection{Reinforcement Learning for Image Generation}

Diffusion and flow-based image generators are typically trained with denoising or flow-matching objectives, which do not directly optimize task-specific evaluation metrics. Diffusion reinforcement learning addresses this limitation by using rewards on sampled images to guide model optimization. Flow-GRPO~\cite{liuFlowGRPOTrainingFlow2025}, DiffusionNFT~\cite{zhengDiffusionNFTOnlineDiffusion2025}, and DiffusionART~\cite{wan2026diffusionart} develop reward-based optimization methods for diffusion and flow models. EditScore~\cite{luo2026editscore} further applies output-level rewards to instruction-guided image editing. In remote sensing, recent RL-based multimodal models, such as GeoVLM-R1~\cite{fiaz2025geovlm} and Geo-R1~\cite{zhang2026geo}, primarily optimize autoregressive reasoning and prediction, while reward-based optimization of diffusion or flow-based generators for dense perception remains underexplored. GeoBanana investigates this direction by applying task-level rewards to its image generation branch, using semantic segmentation accuracy and output validity to refine generated segmentation maps.

\section{GeoBanana Corpus}
\label{sec:data}


We construct GeoBanana Corpus by converting annotations from diverse remote sensing tasks into a unified instruction–response format. Each training request contains an input image, a task instruction, and a target response comprising text, an image, or both. The corpus contains 195{,}968 requests spanning nine tasks from 16 public datasets, as summarized in \cref{tab:corpus}.





\begin{figure*}[h]
\centering
\includegraphics[width=\linewidth]{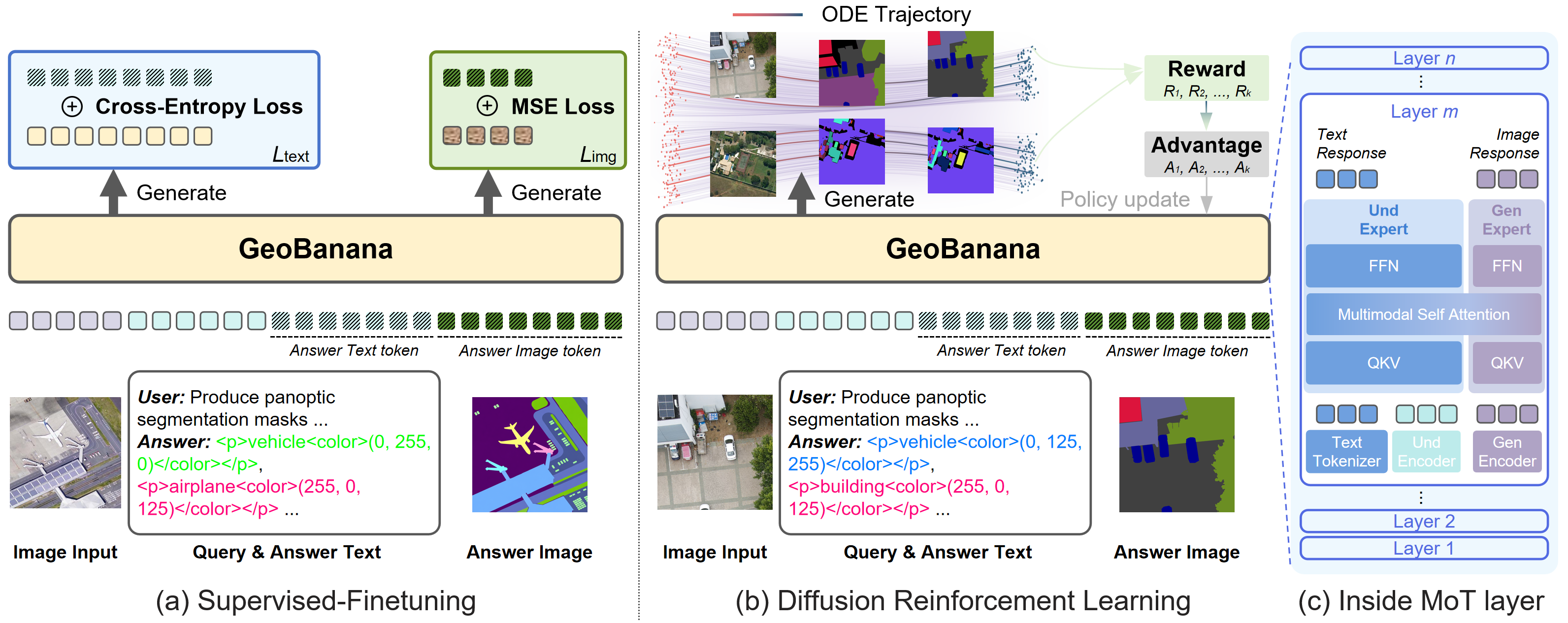}
\caption{\textbf{Overview of the GeoBanana framework.}
(a) Joint supervised fine-tuning with autoregressive text and flow-matching image objectives.
(b) Diffusion reinforcement learning using rewards from generated spatial predictions.
(c) Mixture-of-Transformers (MoT) architecture with separate understanding and generation experts sharing multimodal self-attention.}
\label{fig:framework}
\end{figure*}

SIOR-T~\cite{ouGeoPixMultimodalLarge2025} also supports instance segmentation and visual grounded detection, and iSAID~\cite{zamir2019isaid} provides additional instance supervision.
Semantic segmentation uses DeepGlobe~\cite{demir2018deepglobe}, LoveDA~\cite{wang2021loveda}, UAVid~\cite{lyu2020uavid}, and VDD~\cite{cai2025vdd}, while panoptic segmentation uses BSB~\cite{decarvalho2022bsb} and FineGrip~\cite{zhao2024finegrip}.
DDOS~\cite{kolbeinsson2024ddos}, VRSBench~\cite{li2024vrsbench}, and GeoPixelD~\cite{shabbirGeoPixelPixelGrounding2025} provide relative depth, visual grounding, and grounded caption generation supervision, respectively.




\subsection{Unified Task Representation}

We derive task instructions and targets from source annotations. Semantic segmentation assigns class labels to pixels, while instance segmentation distinguishes individual objects, and panoptic segmentation combines both. Referring segmentation uses language descriptions to identify targets, while interactive segmentation uses points or boxes derived from target annotations. Complete instance annotations also support requests for all objects of a queried category. For visual grounded detection, we derive spatial exemplars from annotated objects and include matching instances as targets. For grounded caption generation, we retain the source description and associate each grounded phrase with the color of its annotated region.

 We encode target responses as text, images, or both, depending on the task. Segmentation-related tasks, grounded caption generation, and visual grounded detection use a text legend paired with an aligned RGB map. Each category or instance is assigned a color recorded in the legend, with an index appended to the category name for individual objects. We render annotated regions in their assigned colors on a black canvas, with panoptic targets containing both category and instance entries. Relative depth is encoded as within-image normalized inverse depth in an 8-bit grayscale image, while visual grounding uses text coordinates for bounding boxes. These representations support joint supervised fine-tuning and task-specific evaluation.

\subsection{Spatially Aware Corpus Construction}
\label{sec:data:geometry}
\label{sec:data:construction}

Building a unified corpus for remote sensing perception requires preserving small objects and scene context while handling densely annotated instances. We cap inputs at 1024 pixels per side to control the cost of diffusion training and sampling. However, resizing large images can erase small targets, while cropping can remove the context needed to interpret referring expressions. Dense instances introduce another constraint, as a single window may contain more objects than the palette of 199 colors can distinguish.

 To preserve small objects, we crop large scenes into native-resolution windows. For requests that depend on scene context, we retain the full image and resize it when it exceeds the input limit. We apply the same spatial transformations to the annotations, using nearest-neighbor resampling for label maps.


When the number of instances exceeds the palette capacity, we recursively group instances by their bounding-box centers until each group fits within the palette. Each group produces a separate request with the full input window and only its assigned instance masks. Grouping does not alter the original instance masks.

\subsection{Corpus Statistics and Data Splits}
\label{sec:data:protocol}

\Cref{tab:corpus} reports each source's full image inventory and available annotations, the number of source images contributing requests after split selection and filtering, and the number of training requests per task. A single annotation may support multiple tasks, and each request may combine several annotations from the same image or window. Source images can therefore produce multiple requests through task derivation, windowing, or instance grouping. For example, instance grouping produces 1{,}992 requests from 589 iSAID~\cite{zamir2019isaid} windows whose instance counts exceed the palette capacity, retaining all annotated instances in those windows.

To reduce data leakage across splits, we assign windows from the same source image and images matched by content across sources to the same split. For DeepGlobe~\cite{demir2018deepglobe}, we construct a validation split from held-out training images because the official validation labels are unavailable. For LoveDA~\cite{wang2021loveda}, UAVid~\cite{lyu2020uavid}, and VDD~\cite{cai2025vdd}, held-out training images supplement the official evaluation splits.



\subsection{Reinforcement Learning Data Selection}
\label{sec:data:rl}

We construct the RL training set from semantic segmentation requests in the SFT training splits of DeepGlobe~\cite{demir2018deepglobe}, LoveDA~\cite{wang2021loveda}, UAVid~\cite{lyu2020uavid}, and VDD~\cite{cai2025vdd}. For each candidate request, we generate an initial response with GeoBanana and retain requests with valid outputs and rewards no greater than 0.95 under \cref{eq:reward}.
We select 288 requests per dataset, yielding 1{,}152 requests in total. Each request provides the input image, instruction, and fixed model-predicted legend for RL rollouts, while the ground-truth category map is used to compute rewards.

\section{Method}
\label{sec:method}

GeoBanana unifies text and image generation for remote sensing perception. We jointly fine-tune the model across diverse tasks, followed by diffusion reinforcement learning to improve spatial prediction quality (\cref{fig:framework}).

\subsection{Unified Text and Image Generation}
\label{sec:method:model}




Given an input image $x$ and a task instruction $q$, which may include point or box prompts, GeoBanana generates a response $y=(t,m)$, where $t$ and $m$ denote text and image outputs, respectively. Depending on the task, either component may be absent. The response formats are defined in \cref{sec:data}. For legend-based predictions, we decode the generated map by assigning each pixel to its nearest palette color and recovering the corresponding category or instance from the generated text.

We initialize GeoBanana from SenseNova-Vision~\cite{hanVisionUnifiedMultimodal2026}, a pretrained text-and-image generator with separate understanding and generation weights within a shared transformer attention context. The understanding branch autoregressively generates text $t$ conditioned on the visual features of $x$ and the instruction $q$. The generation branch predicts denoising velocities in the latent space of a variational autoencoder (VAE), conditioned on the multimodal context. The VAE decoder reconstructs the output image $m$ from the generated latents. When both outputs are required, the generated text conditions image generation at inference.

\begin{table*}[t]
\centering
\caption{\textbf{Category-level segmentation.} Semantic segmentation reports mIoU and mean class accuracy (mAcc, \%); panoptic segmentation reports PQ, SQ, and RQ (\%).
GeoBanana-CategoryRL applies image-level RL trained on the four semantic sources. $\dagger$ marks possible training exposure to the evaluated images.}
\label{tab:category}
\footnotesize
\setlength{\tabcolsep}{0pt}
\begin{tabular*}{\textwidth}{@{\extracolsep{\fill}}l cc cc cc cc ccc ccc@{}}
\toprule
 & \multicolumn{8}{c}{Semantic segmentation} & \multicolumn{6}{c}{Panoptic segmentation} \\
\cmidrule(lr){2-9}\cmidrule(lr){10-15}
 & \multicolumn{2}{c}{DeepGlobe} & \multicolumn{2}{c}{LoveDA} & \multicolumn{2}{c}{UAVid} & \multicolumn{2}{c}{VDD} & \multicolumn{3}{c}{BSB} & \multicolumn{3}{c}{FineGrip} \\
\cmidrule(lr){2-3}\cmidrule(lr){4-5}\cmidrule(lr){6-7}\cmidrule(lr){8-9}\cmidrule(lr){10-12}\cmidrule(lr){13-15}
Method & mIoU & mAcc & mIoU & mAcc & mIoU & mAcc & mIoU & mAcc & PQ & SQ & RQ & PQ & SQ & RQ \\
\midrule
SAM 3 & 27.50 & 34.81 & 28.12 & 32.14 & 37.25 & 44.34 & 43.91 & 49.60 & 31.03 & 64.26 & 38.08 & 4.10 & 17.23 & 5.25 \\
Xiaomi-Lens & 24.83 & 38.50 & 30.29 & 39.27 & 28.18 & 34.65 & 28.76 & 47.92 & 8.04 & 55.68 & 10.52 & 3.70 & 19.61 & 5.11 \\
WeVisOne-VL & 18.07 & 32.84 & 31.30 & 45.36 & 39.40 & 48.41 & 33.71 & 47.88 & 22.88 & 77.98 & 29.13 & 4.64 & 25.58 & 6.13 \\
SenseNova-Vision & 29.94 & 43.26 & 44.98 & 58.40 & 37.83 & 48.97 & 44.75 & 58.69 & 5.26 & 16.31 & 6.44 & 1.31 & 10.09 & 1.82 \\
\midrule
LISAt & 30.90 & 41.26 & 24.52 & 38.22 & 28.75 & 36.38 & 32.80 & 42.49 & 10.91 & 52.65 & 13.34 & 3.61 & 21.65 & 4.67 \\
SegEarth-R1 & 0.22 & 0.25 & 0.67 & 0.71 & 1.00 & 1.12 & 1.43 & 1.59 & 0.90 & 31.51 & 1.17 & 0.22 & 26.10 & 0.37 \\
UniGeoSeg & 10.04\textsuperscript{$\dagger$} & 16.37\textsuperscript{$\dagger$} & 15.78\textsuperscript{$\dagger$} & 20.11\textsuperscript{$\dagger$} & 23.12 & 30.22 & 17.25 & 25.85 & 5.38 & 37.02 & 7.07 & 0.76 & 10.27 & 1.06 \\
\midrule
GeoBanana & 55.51 & 68.17 & 50.99 & 66.23 & 67.95 & 80.45 & 70.85 & 82.84 & \textbf{47.50} & 82.01 & \textbf{55.57} & 49.53 & 75.21 & \textbf{63.47} \\
GeoBanana-CategoryRL & \textbf{56.83} & \textbf{69.65} & \textbf{55.95} & \textbf{70.32} & \textbf{69.96} & \textbf{81.71} & \textbf{77.62} & \textbf{87.96} & 47.26 & \textbf{82.96} & 55.26 & \textbf{49.71} & \textbf{75.39} & \textbf{63.47} \\
\bottomrule
\end{tabular*}
\end{table*}

\begin{figure*}[t]
\centering
\includegraphics[width=\linewidth]{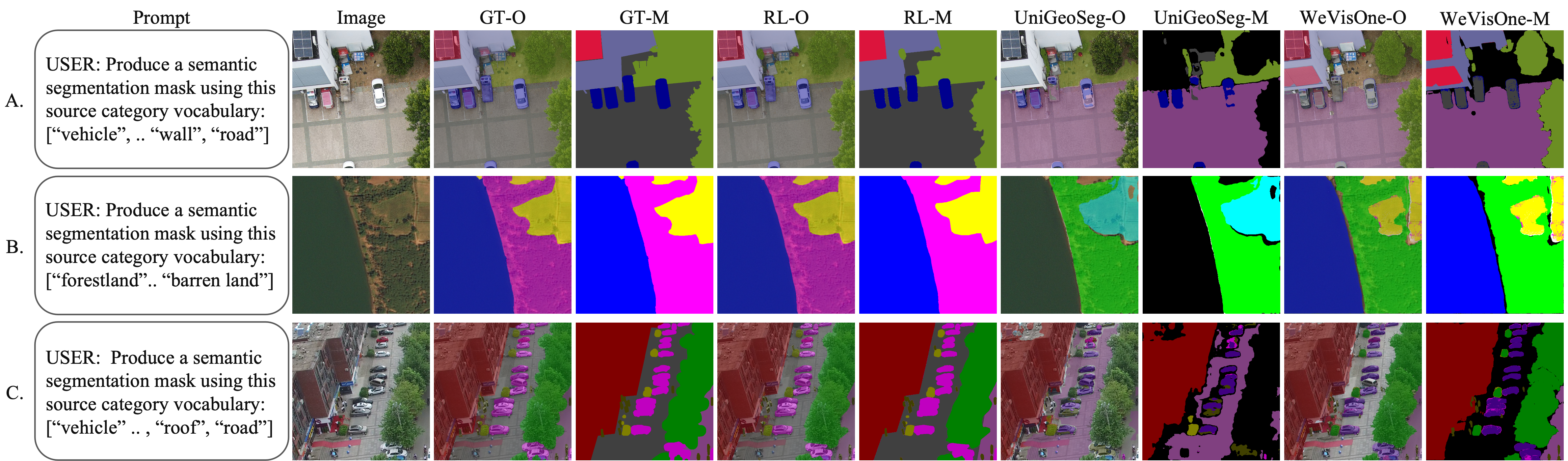}
\caption{\textbf{Qualitative comparison of category-level segmentation.} GeoBanana-CategoryRL (RL) generates one semantic map per request. UniGeoSeg and WeVisOne-VL produce masks that we merge across category queries. Rows show (A) VDD, (B) DeepGlobe, and (C) UAVid. GT denotes ground truth, O denotes masks overlaid on the input image, and M denotes masks shown alone. Colors identify categories consistently within each example.}
\label{fig:category}
\end{figure*}

\begin{table*}[t]
\centering
\caption{\textbf{Referring segmentation.} mIoU and cIoU (\%) on six sources. $\dagger$ marks possible training exposure to the evaluated images, and $\ddagger$ indicates training data from a different split of the same source.}
\label{tab:refseg}
\small
\setlength{\tabcolsep}{0pt}
\begin{tabular*}{\textwidth}{@{\extracolsep{\fill}}l cc cc cc cc cc cc@{}}
\toprule
 & \multicolumn{2}{c}{SIOR-T} & \multicolumn{2}{c}{EarthReason} & \multicolumn{2}{c}{NWPU-Refer} & \multicolumn{2}{c}{RIS-LAD} & \multicolumn{2}{c}{UAVid-RIS} & \multicolumn{2}{c}{VDD-RIS} \\
\cmidrule(lr){2-3}\cmidrule(lr){4-5}\cmidrule(lr){6-7}\cmidrule(lr){8-9}\cmidrule(lr){10-11}\cmidrule(lr){12-13}
Method & mIoU & cIoU & mIoU & cIoU & mIoU & cIoU & mIoU & cIoU & mIoU & cIoU & mIoU & cIoU \\
\midrule
SAM 3 & 25.24 & 25.08 & 1.40 & 1.60 & 26.84 & 32.46 & 33.36 & 40.03 & 35.39 & 36.10 & 37.56 & 42.41 \\
Xiaomi-Lens & 77.15 & 76.76 & 69.41 & 65.06 & 65.39 & \textbf{85.04} & 71.93 & 78.80 & 52.75 & 48.88 & 66.35 & 64.87 \\
WeVisOne-VL & 75.44 & 70.47 & 65.14 & 64.29 & 67.55 & 79.77 & 78.68 & 84.23 & 63.34 & 63.17 & 64.30 & 63.41 \\
SenseNova-Vision & 1.04 & 0.87 & 14.81 & 18.25 & 29.62 & 51.54 & 0.30 & 0.02 & 26.69 & 32.37 & 36.21 & 38.75 \\
\midrule
LISAt & 79.43\textsuperscript{$\dagger$} & 86.29\textsuperscript{$\dagger$} & 57.71 & 59.11 & 42.98 & 69.27 & 48.35 & 61.75 & 39.11 & 47.42 & 43.50 & 44.14 \\
SegEarth-R1 & 85.72\textsuperscript{$\dagger$} & 86.93\textsuperscript{$\dagger$} & 33.65 & 26.94 & 31.31 & 18.43 & 33.78 & 40.49 & 4.60 & 3.07 & 5.73 & 3.41 \\
UniGeoSeg & 86.31\textsuperscript{$\dagger$} & \textbf{87.48}\textsuperscript{$\dagger$} & \textbf{82.00}\textsuperscript{$\ddagger$} & \textbf{84.25}\textsuperscript{$\ddagger$} & 52.01 & 53.51 & 40.96 & 43.54 & 28.36 & 33.30 & 31.11 & 24.67 \\
\midrule
GeoBanana & \textbf{86.61} & 87.03 & 60.23 & 54.99 & \textbf{79.07} & 81.40 & \textbf{79.02} & \textbf{85.52} & \textbf{83.65} & \textbf{87.92} & \textbf{83.08} & \textbf{82.21} \\
\bottomrule
\end{tabular*}
\end{table*}

\begin{table*}[!t]
\centering
\caption{\textbf{Interactive and instance segmentation.} Interactive segmentation uses the initial point or box only and reports mIoU and cIoU (\%); instance segmentation reports mask AP (\%). We compute AP on sampled iSAID patches and full SIOR-T images.
Models without point or box input are marked n/a for interactive segmentation. $\dagger$ marks possible training exposure to the evaluated images.}
\label{tab:interactive_instance}
\small
\setlength{\tabcolsep}{0pt}
\begin{tabular*}{\textwidth}{@{\extracolsep{\fill}}l cc cc cc ccc ccc@{}}
\toprule
 & \multicolumn{6}{c}{Interactive segmentation} & \multicolumn{6}{c}{Instance segmentation} \\
\cmidrule(lr){2-7}\cmidrule(lr){8-13}
 & \multicolumn{2}{c}{SIOR-T} & \multicolumn{2}{c}{NWPU-Refer} & \multicolumn{2}{c}{RIS-LAD} & \multicolumn{3}{c}{iSAID} & \multicolumn{3}{c}{SIOR-T} \\
\cmidrule(lr){2-3}\cmidrule(lr){4-5}\cmidrule(lr){6-7}\cmidrule(lr){8-10}\cmidrule(lr){11-13}
Method & mIoU & cIoU & mIoU & cIoU & mIoU & cIoU & AP & AP$_{50}$ & AP$_{75}$ & AP & AP$_{50}$ & AP$_{75}$ \\
\midrule
SAM 3 & 85.54 & 76.54 & \textbf{90.14} & 89.70 & 88.88 & 91.53 & 7.46 & 15.92 & 5.65 & 4.74 & 8.30 & 4.40 \\
Xiaomi-Lens & 82.60 & 74.95 & 82.65 & 91.25 & 78.62 & 79.71 & 0.79 & 2.32 & 0.53 & 1.39 & 3.68 & 1.21 \\
WeVisOne-VL & n/a & n/a & n/a & n/a & n/a & n/a & 4.65 & 11.85 & 2.71 & 4.17 & 7.78 & 3.77 \\
SenseNova-Vision & 58.81 & 70.51 & 44.07 & 66.13 & 70.72 & 73.07 & 6.21 & 12.23 & 5.40 & 12.48 & 19.65 & 12.53 \\
\midrule
LISAt & n/a & n/a & n/a & n/a & n/a & n/a & 0.11 & 0.20 & 0.11 & 1.15\textsuperscript{$\dagger$} & 2.87\textsuperscript{$\dagger$} & 0.90\textsuperscript{$\dagger$} \\
SegEarth-R1 & n/a & n/a & n/a & n/a & n/a & n/a & 0.03 & 0.08 & 0.02 & 0.26\textsuperscript{$\dagger$} & 0.54\textsuperscript{$\dagger$} & 0.24\textsuperscript{$\dagger$} \\
UniGeoSeg & \textbf{91.49}\textsuperscript{$\dagger$} & \textbf{89.39}\textsuperscript{$\dagger$} & 78.79 & 67.43 & 82.14 & 86.20 & 1.15\textsuperscript{$\dagger$} & 2.47\textsuperscript{$\dagger$} & 0.98\textsuperscript{$\dagger$} & 15.20\textsuperscript{$\dagger$} & 24.76\textsuperscript{$\dagger$} & 15.45\textsuperscript{$\dagger$} \\
\midrule
GeoBanana & 90.34 & 89.35 & 87.53 & \textbf{91.90} & \textbf{90.67} & \textbf{94.22} & \textbf{17.74} & \textbf{32.27} & \textbf{17.34} & \textbf{47.82} & \textbf{64.45} & \textbf{48.77} \\
\bottomrule
\end{tabular*}
\end{table*}

\subsection{Joint Supervised Fine-Tuning}
\label{sec:method:sft}

Related requests supervise different uses of the same visual evidence. An instance mask defines an object's extent, while a referring expression also supervises its selection from language. We jointly train on the GeoBanana Corpus, applying shared text and image objectives to each request's available response components.
Let $\mathcal{T}$ index the supervised response tokens in a batch. The token-averaged text loss is
\begin{equation}
\mathcal{L}_{\text{text}} = -\frac{1}{|\mathcal{T}|}
\sum_{i\in\mathcal{T}} \log p_\theta(t_i\mid t_{<i},x,q),
\label{eq:text_ce}
\end{equation}
where the conditioning variables are those of the request containing token $i$.
For image supervision, let $z_0$ be the VAE latent of the target image $m$. We interpolate it with Gaussian noise $\epsilon\sim\mathcal{N}(0,I)$ as $z_\tau=(1-\tau)z_0+\tau\epsilon$ at noise level $\tau\in[0,1]$. For a supervised latent token $j$, let $v_{\theta,j}$ denote the predicted velocity and $u_j=(\epsilon-z_0)_j$ the target. The flow-matching loss is
\begin{equation}
\mathcal{L}_{\text{img}} = \frac{1}{|\mathcal{V}|}
\sum_{j\in\mathcal{V}}\operatorname{MSE}\!\left(
v_{\theta,j}(z_\tau,\tau\mid x,q,t),u_j\right),
\label{eq:fm}
\end{equation}
where $\mathcal{V}$ indexes supervised latent tokens in the batch and MSE averages over the coordinates of a token. The image is conditioned on the target text when the request provides it. We minimize $\mathcal{L}_{\text{SFT}}=0.25\,\mathcal{L}_{\text{text}}+\mathcal{L}_{\text{img}}$, with each term computed on the requests that provide its corresponding target.
We update the transformer, the vision encoder, and its connector, and keep the VAE frozen so that the latent space in which targets are defined does not move.
An exponential moving average of the weights is used for inference.

\subsection{Image-Level Reinforcement Learning for Category-Level Segmentation}
\label{sec:method:rl}

The common representation also connects task-level evaluation to the shared generation mechanism: a sampled spatial prediction can be decoded, scored, and used to update the branch that produced it. We instantiate this feedback path through category-level segmentation, where one map jointly describes object categories and extended land-cover regions. Starting from the joint SFT checkpoint, we condition all rollouts for a request on the input image $x$, the instruction $q$, and the same model-predicted legend $\hat t$. We decode each sampled image $m$ under $\hat t$ and compute its reward against the ground-truth category map $g$ as
\begin{equation}
r(m) = \alpha\,\operatorname{mIoU}\!\bigl(\hat g(m,\hat t),g\bigr)
       + \beta\,\operatorname{valid}(m,\hat t),
\label{eq:reward}
\end{equation}
where $\alpha$ and $\beta$ weight the mIoU and validity terms, respectively. The mIoU is computed within the image and averaged over the categories present in $g$, with unlabeled pixels of $g$ excluded.
Present categories receive equal weight regardless of area; those omitted from the fixed legend contribute zero IoU for every candidate.
Validity requires a nonblack pixel and at least 95\% of pixels within Euclidean RGB distance 48 of black or a legend color.

Following DiffusionART~\cite{wan2026diffusionart}, we perform reinforcement learning through reward-guided velocity regression,
\begin{equation}
\mathcal{L}_{\mathrm{RL}}
=\mathbb{E}_{s}\!\left[
 w(s)\,\operatorname{MSE}\!\left(v_\theta(s),
 \operatorname{sg}[v_{\mathrm{ART}}(s)]\right)\right],
\label{eq:art}
\end{equation}
where $s=(z_\tau,\tau,x,q,\hat t)$ is a sampled denoising state and $\operatorname{sg}$ stops gradients through the target. The weight $w(s)$ combines timestep weighting and update masking. For $N$ maps sampled for one request, let $z_0^{(i)}$ and $r_i$ denote their final latents and rewards. The reward-guided target is
\begin{equation}
\begin{aligned}
 C &= \frac{1}{N}\sum_{i=1}^{N}(r_i-\bar r)(z_0^{(i)}-\bar z_0),\\
 v_{\mathrm{ART}}(s) &= v_{\mathrm{old}}(s)
 -\eta\,\frac{C}{\operatorname{RMS}(C)+\delta},
\end{aligned}
\label{eq:art_target}
\end{equation}
where bars denote request-level means, $v_{\mathrm{old}}$ is the frozen rollout velocity, and $\delta>0$ ensures numerical stability. The minus sign follows our noise-directed velocity convention $u=\epsilon-z_0$, and $\eta=0.5$ controls guidance strength.
We update only low-rank adapters in the shared image generation branch, using single-source batches at each source's prepared resolution. We sample four maps per request and train on all denoising transitions except the last. The checkpoint is selected on validation requests from the four semantic sources and evaluated on semantic and panoptic outputs.

\section{Experiments}
\label{sec:experiments}

We evaluate whether one supervised checkpoint can produce the requested discrete, continuous, and textual predictions, and whether rewards on semantic maps can further improve its image generation branch.

\subsection{Implementation Details}
\label{sec:exp:impl}

We initialize GeoBanana from SenseNova-Vision~\cite{hanVisionUnifiedMultimodal2026} and perform supervised fine-tuning (SFT) on the GeoBanana Corpus for 6{,}602 updates on 8*A800 GPUs using AdamW. We maintain an exponential moving average of the weights with a decay of 0.995. Input sides range from 512 to 1024 pixels, and the latent stride is 16.
To obtain GeoBanana-CategoryRL, we train LoRA adapters~\cite{hu2022lora} with rank $r=64$ and scaling parameter $\alpha_{\mathrm{LoRA}}=128$ only in the generation branch using image-level RL. We set $\alpha=0.9$ and $\beta=0.1$ in \cref{eq:reward}. Each update uses 16 requests with 4 samples per request, generated in 10 denoising steps with classifier-free guidance disabled. We select the checkpoint with the highest mean validation mIoU across the four semantic sources.

At inference, SenseNova-Vision, GeoBanana, and GeoBanana-CategoryRL use 50 denoising steps, a classifier-free guidance scale of 4, and seed 42 for image generation.
We score large images per window and ignore pixels marked black in the segmentation ground truth.

\subsection{Category-Level Segmentation}
\label{sec:exp:category}

Semantic segmentation assigns a category to each labeled pixel, and panoptic segmentation also distinguishes individual objects within countable categories. We report mIoU and mean class accuracy for semantic maps, and PQ, SQ, and RQ for panoptic maps.
We compare GeoBanana with the general-domain models SAM~3~\cite{carion2026sam3}, Xiaomi-Lens~\cite{fu2026xiaomilens}, WeVisOne-VL~\cite{liang2026wevisone}, and zero-shot SenseNova-Vision. We also evaluate the remote sensing MLLMs LISAt~\cite{quenum2025lisat}, SegEarth-R1~\cite{li2025segearthr1}, and UniGeoSeg~\cite{niUniGeoSeg2026} on the tasks each supports.
We evaluate released checkpoints without further fine-tuning. Evaluation details appear in Appendix~\ref{app:evaluation-protocol}.

For models evaluated through per-category mask queries, we merge their outputs by assigning each pixel to the highest-scoring mask that covers it.
The composed masks cover only 3.4\%--6.1\% of the canvas for SegEarth-R1 and 17.1\%--50.9\% for UniGeoSeg, indicating incomplete scene coverage under category-name queries. Binary-mask overlaps are resolved by vocabulary order, and class masks are not split into connected components for instance or panoptic scoring.
As shown in \cref{tab:category}, GeoBanana generates a single multi-category map, reaching 67.95\% mIoU on UAVid and a leading 47.50\% PQ on BSB. The semantic and panoptic results establish that the common legend-and-map representation can express both category regions and separately identified objects.

GeoBanana-CategoryRL applies the category-weighted image reward to the four semantic training sources. As shown in \cref{tab:category}, it achieves the highest mIoU and mean class accuracy on all four sources, improving mIoU over GeoBanana by 1.32 percentage points on DeepGlobe, 4.96 on LoveDA, 2.01 on UAVid, and 6.77 on VDD.
Panoptic PQ decreases by 0.24 points on BSB and increases by 0.18 points on FineGrip, where GeoBanana-CategoryRL leads with 49.71\% PQ. These semantic gains show that task-level feedback can effectively refine the jointly supervised generation branch. The mixed panoptic changes do not establish positive transfer beyond semantic segmentation.

\Cref{fig:category} shows vehicles together with road and vegetation in VDD, water and adjacent land cover in DeepGlobe, and small vehicles within UAVid's road and building layout. GeoBanana-CategoryRL represents objects and extended regions in one map, while the composed baseline maps leave areas uncovered or misclassify adjoining regions.

\subsection{Instance-Level Segmentation}
\label{sec:exp:instance}

Instance-level segmentation delineates targets specified by referring expressions, point or box cues, or category queries. We report mIoU and cIoU for target overlap and mask AP for instance separation.
We use the same comparison models as for category-level segmentation and evaluate each on the tasks it supports.
As shown in \cref{tab:refseg}, GeoBanana achieves the highest reported referring mIoU on five of six datasets, including 86.61\% on SIOR-T, 83.65\% on UAVid-RIS, and 83.08\% on VDD-RIS.
As shown in \cref{tab:interactive_instance}, GeoBanana reaches 90.67\% mIoU on RIS-LAD given an initial point or box and leads in cumulative IoU on NWPU-Refer and RIS-LAD. On category queries, it achieves the highest reported mask AP, AP50, and AP75 on both iSAID patches and full SIOR-T images. Its mask AP of 17.74\% and 47.82\% exceeds the next-highest reported score by 10.28 and 32.62 percentage points, respectively. These results demonstrate target selection and object separation within one checkpoint, without isolating gains from joint versus separate training.

On EarthReason, GeoBanana trails UniGeoSeg and WeVisOne-VL on both referring metrics and LISAt on cIoU. On SIOR-T, it trails UniGeoSeg in referring cIoU and both interactive metrics. SAM~3 leads in interactive mIoU on NWPU-Refer.
Under our evaluation protocol, SAM~3 returns no mask above its released 0.5 threshold for 98.5\% of queries. For instance segmentation, LISAt, SegEarth-R1, and UniGeoSeg yield one segment per predicted class under our adapters, compared with 18.61 ground-truth instances per class on iSAID. Both behaviors limit recall under this protocol.
See Appendix~\ref{app:low-segmentation-scores} for additional diagnostics.

\begin{table}[h]
\vspace{-4pt}
\centering
\caption{\textbf{Depth and grounding results.} Accuracy, mask AP$_{50}$, precision, and recall are percentages. Instance precision and recall use IoU 0.5. Bold marks the best reported values.}
\label{tab:depth_grounding_tasks}
\small
\renewcommand{\arraystretch}{0.92}
\begin{tabular*}{\columnwidth}{@{\extracolsep{\fill}}lrrr@{}}
\toprule
\multicolumn{4}{@{}l}{\textbf{Relative depth estimation · DDOS}} \\
Method & & MAE $\downarrow$ & RMSE $\downarrow$ \\
\cmidrule(l){3-4}
SenseNova-Vision & & 0.1404 & 0.1972 \\
GeoBanana & & \textbf{0.0609} & \textbf{0.0966} \\
\midrule
\multicolumn{4}{@{}l}{\textbf{Visual grounding · VRSBench}} \\
Method & & Acc@0.5 & Acc@0.7 \\
\cmidrule(l){3-4}
GeoChat & & 49.8 & 19.9 \\
GeoBanana & & \textbf{84.90} & \textbf{71.70} \\
\midrule
\multicolumn{4}{@{}l}{\textbf{Grounded caption generation · GeoPixelD}} \\
Method & CIDEr & METEOR & Mask AP$_{50}$ \\
\cmidrule(l){2-4}
GeoPixel & 21.6 & 24.0 & 19.0 \\
SenseNova-Vision & 0.60 & 9.06 & 16.78 \\
GeoBanana & \textbf{23.17} & \textbf{25.91} & \textbf{49.42} \\
\midrule
\multicolumn{4}{@{}l}{\textbf{Visual grounded detection · SIOR-T}} \\
Method & Mask AP$_{50}$ & Precision & Recall \\
\cmidrule(l){2-4}
SenseNova-Vision & 8.51 & 68.18 & 9.49 \\
Xiaomi-Lens & 30.44 & 83.58 & 35.44 \\
GeoBanana & \textbf{82.09} & \textbf{91.39} & \textbf{85.56} \\
\bottomrule
\end{tabular*}
\end{table}

\subsection{Relative Depth Estimation}
\label{sec:exp:depth}

Relative depth estimation represents scene geometry through an inverse-depth value at each pixel. We report MAE and RMSE on normalized targets.
As shown in \cref{tab:depth_grounding_tasks}, GeoBanana lowers MAE from 0.1404 to 0.0609 and RMSE from 0.1972 to 0.0966 on DDOS. The reduction from the zero-shot initialization shows that SFT adapts the image branch to continuous geometry as well as discrete masks.


\subsection{Visual Grounding}
\label{sec:exp:grounding}

Visual grounding localizes an object specified by a referring expression through bounding-box coordinates. Acc@0.5 and Acc@0.7 measure the fraction of predictions exceeding the respective box IoU thresholds.
As shown in \cref{tab:depth_grounding_tasks}, GeoBanana achieves 84.90\% Acc@0.5 and 71.70\% Acc@0.7 on VRSBench. The stricter-threshold result supports spatial localization through textual coordinates. We include published GeoChat~\cite{kuckrejaGeoChatGroundedLarge2024a,li2024vrsbench} results for reference.

\subsection{Grounded Caption Generation}
\label{sec:exp:gcg}

Grounded caption generation describes a scene and links phrases in the caption to pixel-level regions.
CIDEr and METEOR evaluate the description, while mask AP50 evaluates its associated regions.
As shown in \cref{tab:depth_grounding_tasks}, on GeoPixelD~\cite{shabbirGeoPixelPixelGrounding2025}, GeoBanana improves over zero-shot SenseNova-Vision from 0.60 to 23.17 CIDEr, from 9.06 to 25.91 METEOR, and from 16.78\% to 49.42\% mask AP50. The gains cover both caption quality and phrase grounding.

\subsection{Visual Grounded Detection}
\label{sec:exp:vgd}

Visual grounded detection uses spatial exemplars to specify which categories to find in the image. Mask AP50 measures instance detection, and precision and recall at IoU 0.5 distinguish false detections from missed objects.
As shown in \cref{tab:depth_grounding_tasks}, GeoBanana reaches 82.09\% mask AP50, with 91.39\% instance precision and 85.56\% recall on SIOR-T~\cite{ouGeoPixMultimodalLarge2025}. The precision and recall support exemplar-based instance selection with limited false detections. More qualitative examples are shown in Appendix~\ref{app:predictions}.

\section{Conclusion}
\label{sec:conclusion}

GeoBanana connects common representations, multi-task supervision, and output-level feedback in a unified generative learning framework for remote sensing perception. The corpus organizes annotations as text-and-image responses while preserving spatial detail, referring context, and instance identity, enabling joint supervised learning within one model.
Experimental results show that a single checkpoint supports diverse tasks, including segmentation, relative depth estimation, visual grounding, and grounded caption generation. Category-level reinforcement learning demonstrates that this shared generation mechanism can also learn effectively from evaluation of its spatial predictions, improving semantic segmentation mIoU and mAcc on all four evaluated sources. Extending this feedback path to additional spatial outputs, application-specific criteria, and cross-task consistency can broaden remote sensing capabilities.

\clearpage
\section*{LLM Usage Statement}

The authors used ChatGPT to assist with manuscript drafting, language editing, related work preparation, and figure generation and refinement. All AI-assisted content was reviewed and revised by the authors.

{
    \small
    \bibliographystyle{ieeenat_fullname}
    \bibliography{main}
}

\clearpage
\twocolumn[{%
\begin{center}
  \Large\textbf{\thetitle}\\[0.5em]
  Supplementary Material
\end{center}
\vspace{1em}
}]
\appendix

\section{Qualitative Results and Comparisons}
\label{app:predictions}

For each of the nine tasks, we first show four selected GeoBanana predictions to illustrate the response format in \cref{sec:method:model}, then compare outputs on matched evaluation requests. The comparisons examine category assignment, spatial coverage, instance separation, or localization as appropriate to each task. Instructions and responses are abbreviated in the panels. Mask colors are local to each output unless a shared category palette is specified; comparisons therefore follow region geometry and associated labels. Aggregate results appear in \cref{tab:category,tab:refseg,tab:interactive_instance,tab:depth_grounding_tasks}.

\paragraph{Selection and scoring.}
The segmentation comparisons show all evaluated models on each selected request; interactive comparisons include only models that accept spatial prompts. Stored output images are shown even when empty or lacking the legend required for scoring. We select requests on which GeoBanana scores at least 0.65 and exceeds every comparison model with a drawable output by at least 0.15, using one request per source image and excluding GeoBanana training images. Selection uses class mIoU for semantic segmentation, PQ for panoptic segmentation, mask F1 at 0.5 IoU for instance segmentation, and mask IoU on labeled reference pixels for referring and interactive segmentation. For the latter two tasks, this score does not penalize predictions outside the labeled reference, so we additionally discard near-full-image masks. The remaining tasks use selected matched pairs, with the caption example fixed before GeoPixel inference. These examples illustrate specific output differences rather than their frequency across the evaluation populations.

\subsection{Category-Level Segmentation}
\label{app:predictions:category}

Category-level segmentation comprises two tasks, semantic segmentation and panoptic segmentation. Both take an image and an instruction listing the source categories. Semantic segmentation assigns a category to each pixel. Panoptic segmentation also distinguishes individual objects within countable categories. Both return an aligned RGB map and a text legend that identifies the category and, where applicable, the instance encoded by each color.

\begin{figure*}[t]
\centering
\includegraphics[width=\linewidth]{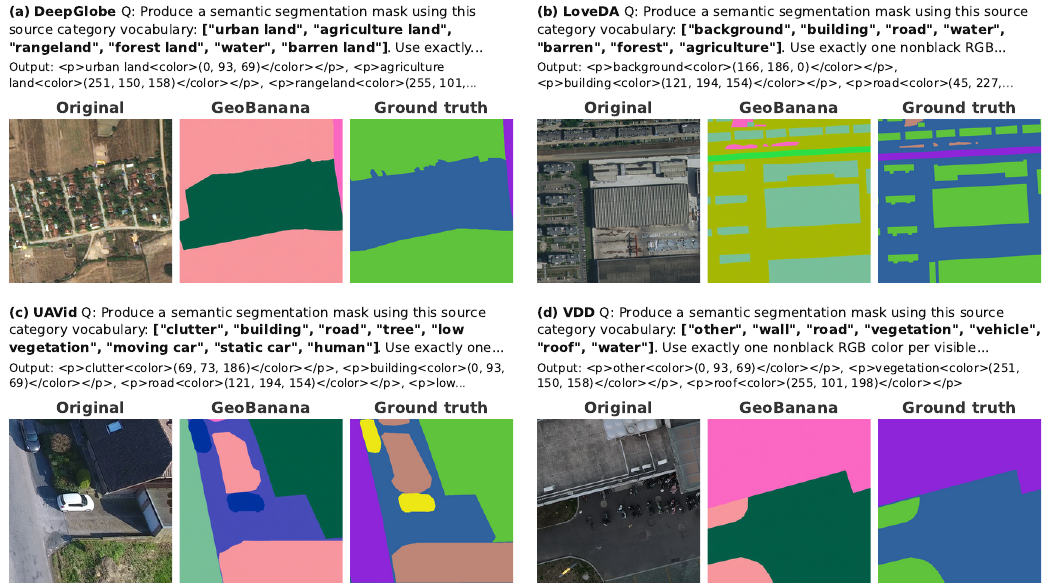}
\caption{\textbf{Semantic segmentation.} Each example shows the input image, GeoBanana prediction, and ground truth.}
\label{fig:app:semantic}
\end{figure*}

\paragraph{Semantic segmentation.} \Cref{fig:app:semantic} illustrates how one category per pixel represents regions at different scales. DeepGlobe in panel~(a) shows a built-up strip between agricultural areas. LoveDA in panel~(b) shows individual building footprints and a narrow road. In UAVid panel~(c), the prediction follows the building and road layout and picks out parked cars, but it also assigns a small area to the human class, which is absent from the reference. VDD in panel~(d) shows a broad roof adjoining an open paved area, with vegetation along the left edge.

\begin{figure*}[t]
\centering
\includegraphics[width=\linewidth]{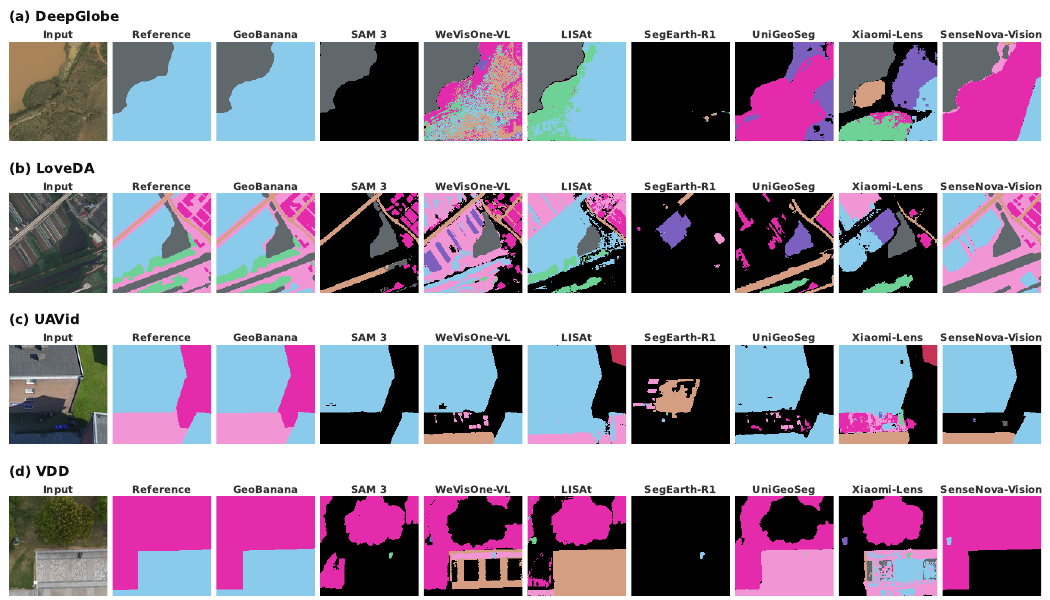}
\caption{\textbf{Qualitative comparison of semantic segmentation.} Rows show DeepGlobe, LoveDA, UAVid, and VDD. Colors identify categories consistently within each row; black denotes unlabeled pixels.}
\label{fig:app:multi-semantic}
\end{figure*}

\begin{figure*}[t]
\centering
\includegraphics[width=\linewidth]{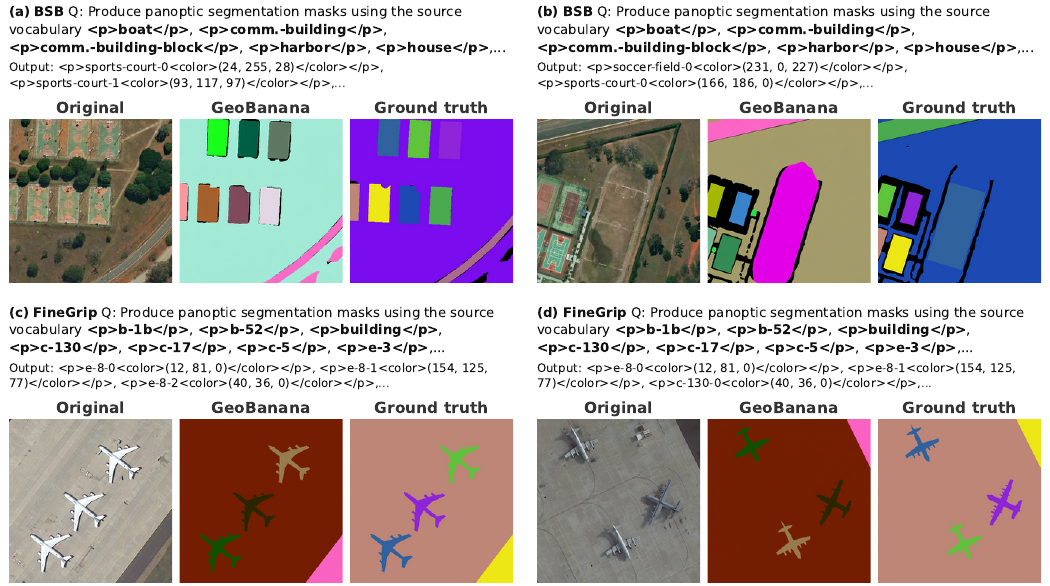}
\caption{\textbf{Panoptic segmentation.} BSB and FineGrip examples show indexed objects and shared scene categories.}
\label{fig:app:panoptic}
\par\medskip

\centering
\includegraphics[width=\linewidth]{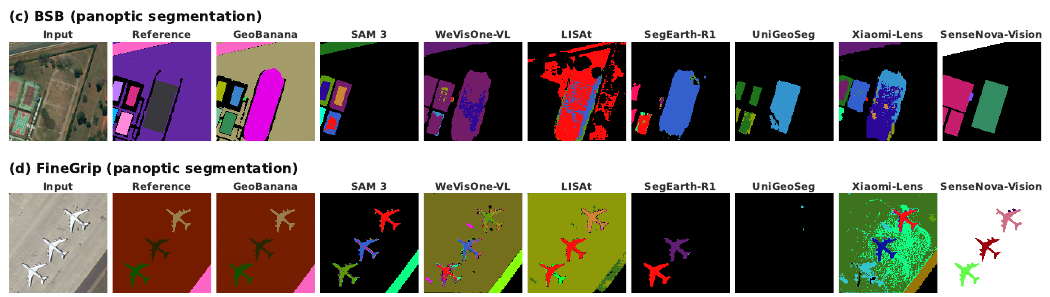}
\caption{\textbf{Qualitative comparison of panoptic segmentation.} Rows (c) and (d) show BSB and FineGrip. Colors distinguish instances within each output.}
\label{fig:app:multi-instance-panoptic}
\end{figure*}

\begin{figure*}[t]
\centering
\includegraphics[width=\linewidth]{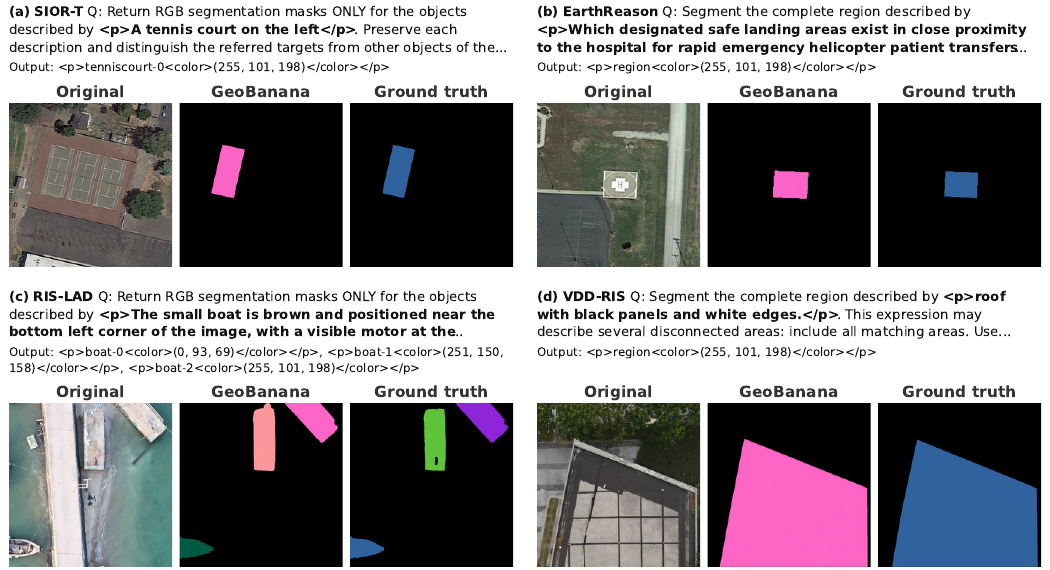}
\caption{\textbf{Referring segmentation.} Natural-language expressions specify the objects or regions to segment.}
\label{fig:app:refseg}
\par\medskip

\centering
\includegraphics[width=\linewidth]{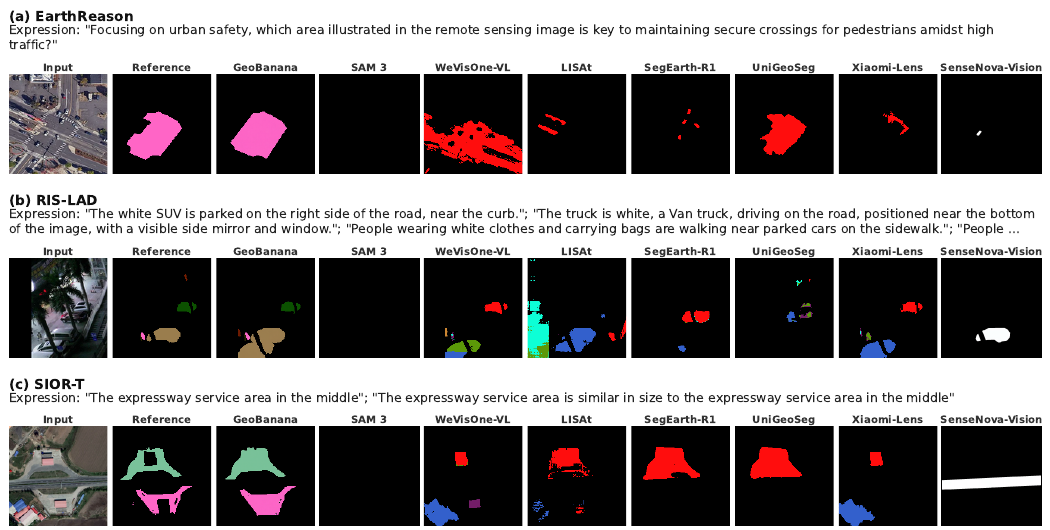}
\caption{\textbf{Qualitative comparison of referring segmentation.} Rows show EarthReason, RIS-LAD, and SIOR-T. Expressions appear above each row.}
\label{fig:app:multi-refseg-a}
\end{figure*}

\begin{figure*}[t]
\centering
\includegraphics[width=\linewidth]{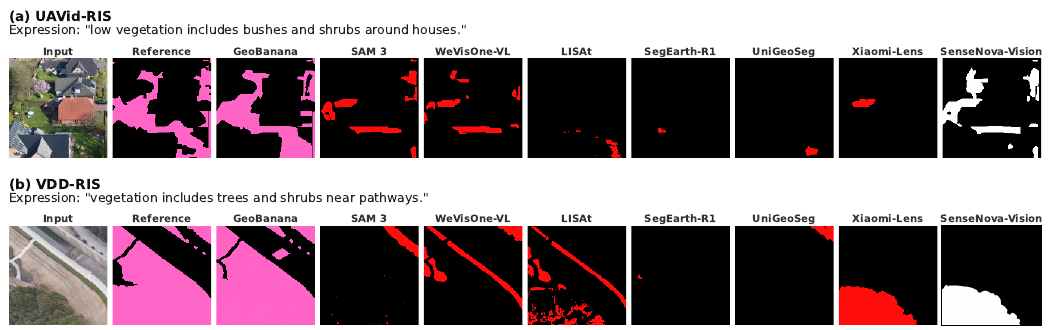}
\caption{\textbf{Qualitative comparison of referring segmentation.} Rows show UAVid-RIS and VDD-RIS. Both expressions specify vegetation distributed across several areas.}
\label{fig:app:multi-refseg-b}
\end{figure*}

\begin{figure*}[t]
\centering
\includegraphics[width=\linewidth]{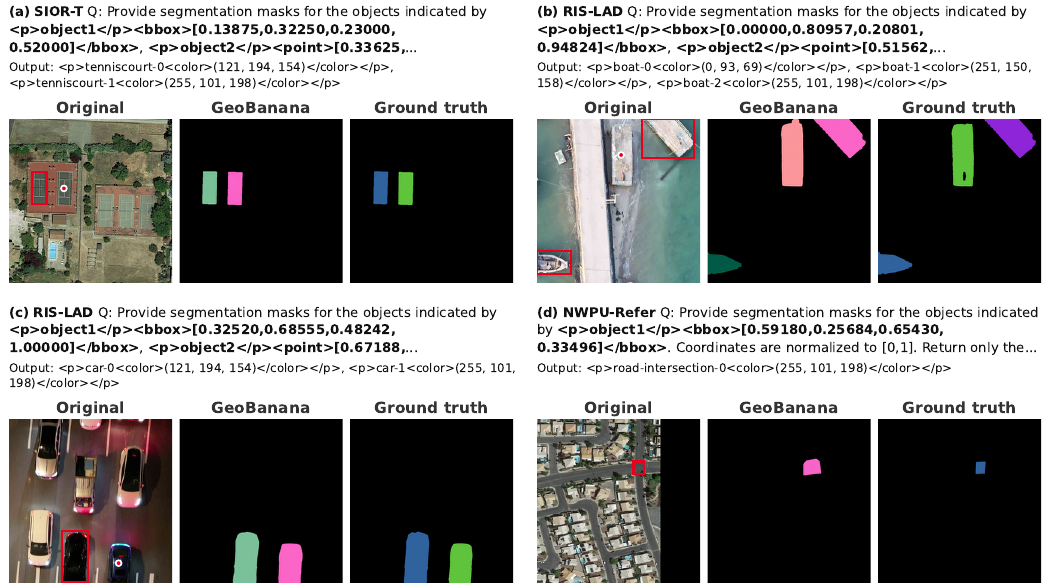}
\caption{\textbf{Interactive segmentation.} Red points and boxes indicate the supplied cues on the input image.}
\label{fig:app:interactive}
\end{figure*}

\begin{figure*}[t]
\centering
\includegraphics[width=\linewidth]{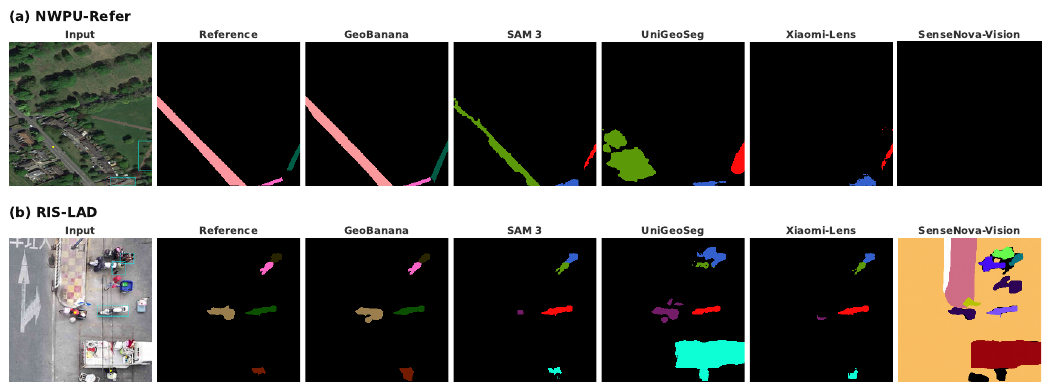}
\caption{\textbf{Qualitative comparison of interactive segmentation.} Rows show NWPU-Refer and RIS-LAD. Points and boxes on the input image specify the targets.}
\label{fig:app:multi-interactive}
\end{figure*}

\begin{figure*}[t]
\centering
\includegraphics[width=\linewidth]{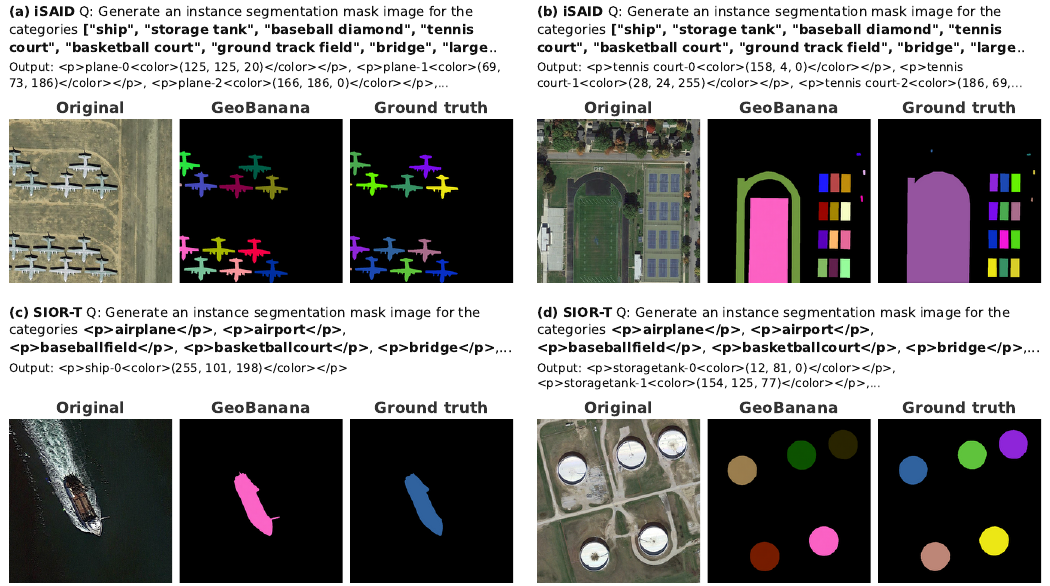}
\caption{\textbf{Instance segmentation.} Category queries specify the objects to segment in iSAID and SIOR-T.}
\label{fig:app:instance}
\end{figure*}

\begin{figure*}[t]
\centering
\includegraphics[width=\linewidth]{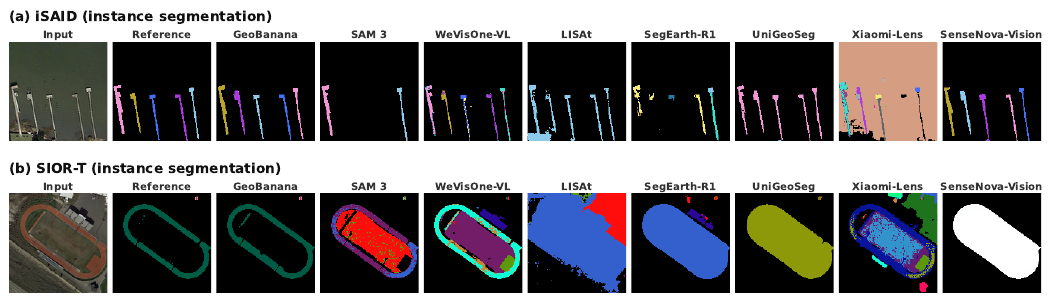}
\caption{\textbf{Qualitative comparison of instance segmentation.} Rows (a) and (b) show iSAID and SIOR-T. Colors distinguish instances within each output.}
\label{fig:app:multi-instance}
\end{figure*}

\begin{figure*}[t]
\centering
\includegraphics[width=\linewidth]{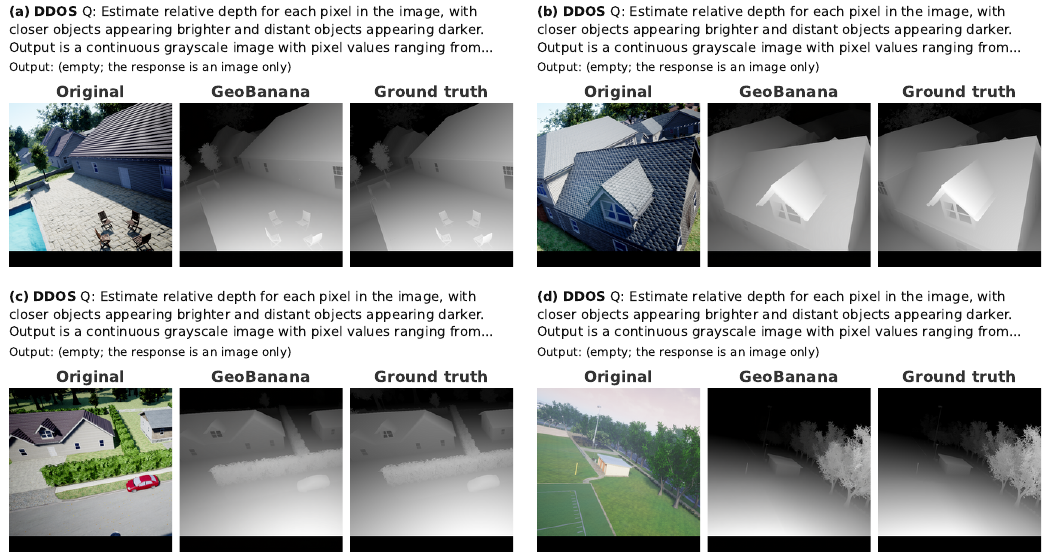}
\caption{\textbf{Relative depth estimation on DDOS.} Brighter grayscale values represent nearer surfaces.}
\label{fig:app:relative_height}
\end{figure*}

\begin{figure*}[!t]

\centering
\includegraphics[width=\linewidth]{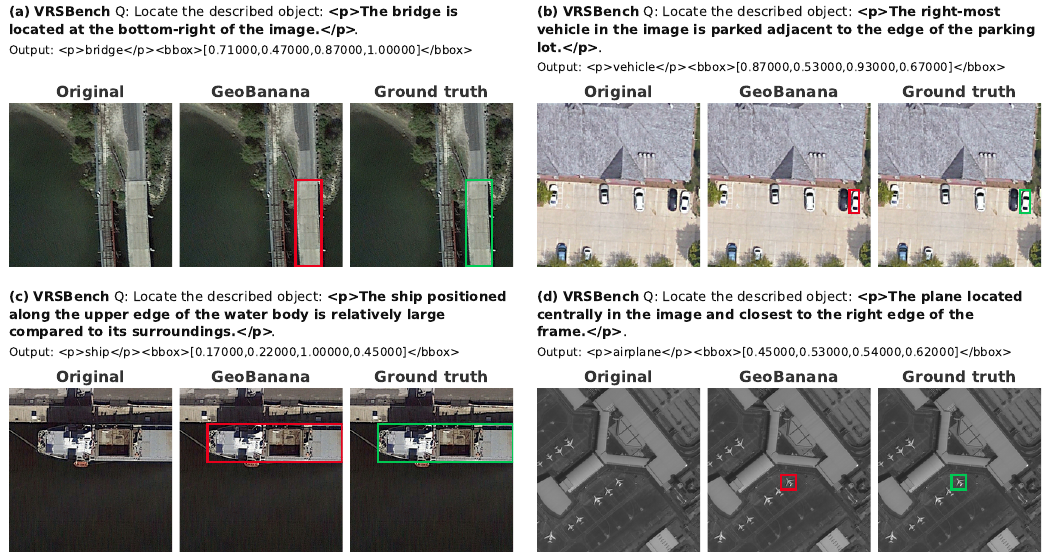}
\caption{\textbf{Visual grounding on VRSBench.} Predicted boxes are red and ground-truth boxes are green.}
\label{fig:app:grounding}

\centering
\includegraphics[width=\linewidth]{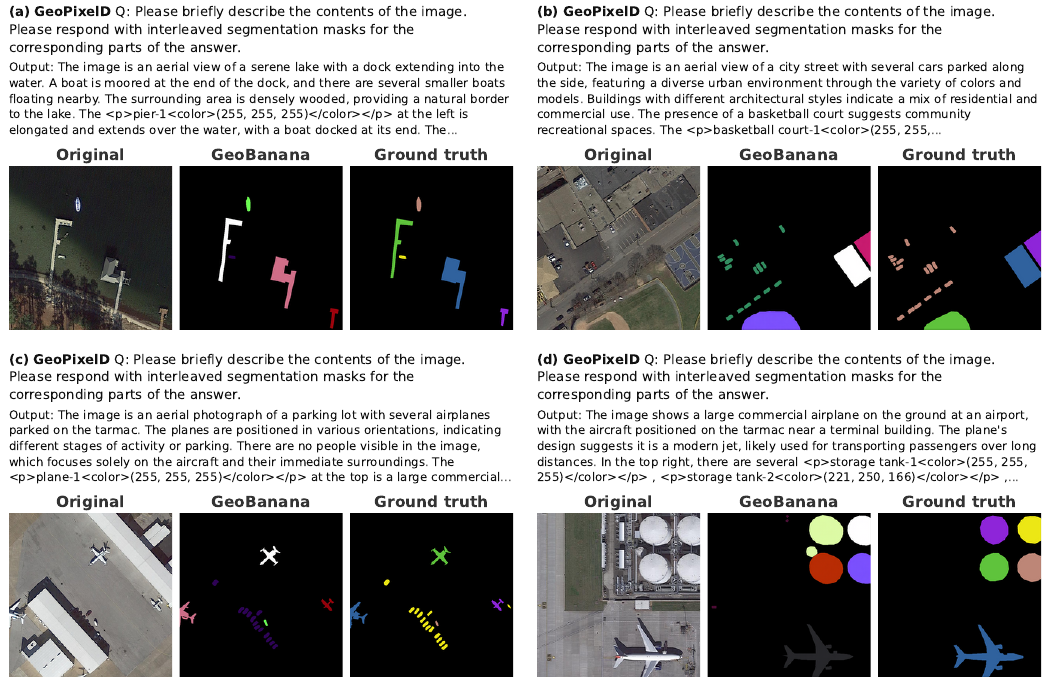}
\caption{\textbf{Grounded caption generation on GeoPixelD.} Caption phrases link to the regions identified by mask colors.}
\label{fig:app:gcg}
\end{figure*}

\begin{figure*}[t]
\centering
\includegraphics[width=\linewidth]{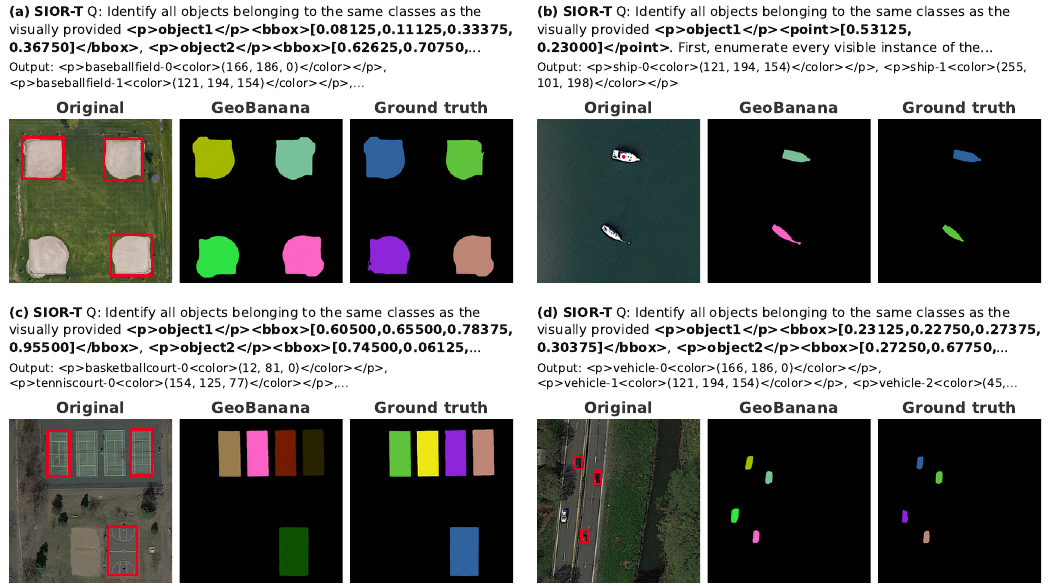}
\caption{\textbf{Visual grounded detection on SIOR-T.} Red cues identify exemplars for the category search.}
\label{fig:app:vgd}
\end{figure*}

\paragraph{Semantic comparison.} In the DeepGlobe row of \cref{fig:app:multi-semantic}, the reference contains only water and agriculture land separated by a curved shoreline. GeoBanana reproduces both classes and the shoreline. SAM~3 labels the water and leaves the land unlabeled, LISAt marks a band along the shore as rangeland, and WeVisOne-VL, UniGeoSeg, Xiaomi-Lens and SenseNova-Vision cover much of the agricultural land with forest, barren or urban labels. SegEarth-R1 labels almost no pixels. The LoveDA tile contains agriculture, water, roads, buildings, forest strips and background, and GeoBanana recovers all six classes with the reference layout. SAM~3 returns only buildings, roads and water, WeVisOne-VL labels the greenhouse strips as barren land, and SegEarth-R1 and UniGeoSeg assign the pond to barren land. In the oblique UAVid view, the reference contains a building roof, a lawn labeled low vegetation and a courtyard labeled clutter. GeoBanana matches all three regions, whereas no comparison model labels the lawn as low vegetation; SAM~3 finds only the building, and WeVisOne-VL, Xiaomi-Lens and SenseNova-Vision label the courtyard as road. The VDD reference annotates a rooftop structure as \emph{other} and the surrounding trees and grass as vegetation. GeoBanana follows this annotation, while LISAt and WeVisOne-VL label the structure as wall, UniGeoSeg labels it as road, and SAM~3 and SenseNova-Vision leave it unlabeled.

\paragraph{Panoptic segmentation.} \Cref{fig:app:panoptic} shows how the map retains instance identities alongside shared surface labels. The BSB prediction in panel~(a) gives adjacent courts separate masks, while BSB panel~(b) includes a larger soccer field whose predicted footprint extends beyond the reference. In FineGrip panel~(c), the prediction separates three E-8 aircraft on the same hardstand. In FineGrip panel~(d), it separates the three aircraft and identifies the C-130, but labels the two P-3C aircraft as E-8. Both FineGrip predictions map the hardstand and adjacent land as shared categories.

\paragraph{Panoptic comparison.} In \cref{fig:app:multi-instance-panoptic}, the BSB scene contains a soccer field, four sports courts, permeable ground and a street. GeoBanana recovers these segments but adds one small-construction segment. SAM~3 segments the courts and the soccer field but splits the courts into extra instances and misses the permeable ground, while the other comparison models leave most of the scene unlabeled or predict building classes absent from the reference. In the FineGrip row, three E-8 aircraft stand on a hardstand next to land. GeoBanana names the aircraft type and segments both stuff classes. The comparison models find the aircraft silhouettes but assign other types such as B-52, C-17 or C-5, or the generic label \emph{airplane}; SAM~3 also labels the background as runway.

\subsection{Instance-Level Segmentation}
\label{app:predictions:instance}

Instance-level segmentation comprises three tasks, referring segmentation, interactive segmentation, and instance segmentation. Referring segmentation specifies targets through natural-language expressions, interactive segmentation through points or boxes, and instance segmentation through category names. For instance segmentation, the model must find all instances of the queried categories across the image. Each task takes the image alongside its instruction and returns an aligned RGB mask image with a text legend identifying the regions or instances.

\paragraph{Referring segmentation.} \Cref{fig:app:refseg} shows how an expression selects an object or a complete region. In SIOR-T panel~(a), relative position distinguishes one tennis court from adjacent courts. In EarthReason panel~(b), the emergency-transfer question identifies a helipad through its function. In RIS-LAD panel~(c), descriptions of appearance and position distinguish three boats, including boats cut by the image boundary. In VDD-RIS panel~(d), black panels and white edging identify the roof, and the mask traces its slanted boundary.

\paragraph{Referring comparison.} The EarthReason expression in \cref{fig:app:multi-refseg-a} asks which area keeps pedestrians safe at a busy crossing without naming the target. GeoBanana segments the intersection. UniGeoSeg localizes the intersection but covers only part of it, WeVisOne-VL spreads its mask over the surrounding roads, and LISAt, SegEarth-R1 and Xiaomi-Lens return small fragments. The RIS-LAD expressions describe an SUV, a van and three groups of pedestrians in a low-altitude street view. GeoBanana returns a mask for each target, although its van mask extends beyond the reference outline. The comparison models find at most some of the targets, and LISAt adds a large false region on the left. The SIOR-T expression refers to two expressway service areas, the second defined by its size relative to the first. GeoBanana segments both areas but fills the courtyard of the upper area, which the reference excludes. SegEarth-R1 and UniGeoSeg segment only the upper area, LISAt returns part of it, and WeVisOne-VL and Xiaomi-Lens segment other buildings.

Both expressions in \cref{fig:app:multi-refseg-b} describe vegetation that forms several disconnected areas. In the UAVid-RIS row, the low vegetation around the houses consists of separate garden areas. GeoBanana returns them as one region that extends slightly beyond the reference at the bottom. The comparison models return isolated patches, and SegEarth-R1 and UniGeoSeg return almost nothing. In the VDD-RIS row, trees and shrubs along the pathways cover most of the lower half of the image. GeoBanana follows the vegetation boundary and the cut-outs for the paths. WeVisOne-VL and LISAt segment the strip along the road edge, Xiaomi-Lens covers only the bottom of the region, and the SAM~3 mask does not overlap the reference.

\paragraph{Interactive segmentation.} \Cref{fig:app:interactive} illustrates how initial points and boxes in normalized image coordinates specify which objects to segment. In SIOR-T panel~(a), one box and one point select two courts among several. The RIS-LAD cues in panel~(b) address three boats along a pier, including partially visible boats. Panel~(c), also from RIS-LAD, separates two prompted cars from nearby cars. In NWPU-Refer panel~(d), a single box selects a road intersection, and the predicted region extends beyond the reference footprint.

\paragraph{Interactive comparison.} In the NWPU-Refer row of \cref{fig:app:multi-interactive}, the prompts mark three road segments. GeoBanana segments all three at full width. SAM~3 traces the main road more thinly, UniGeoSeg places its mask on a field instead, and Xiaomi-Lens returns only the short segments at the image border. In the RIS-LAD row, five prompts mark a motorcycle, a tricycle and three pedestrians, and GeoBanana returns the five instances with the reference extents. SAM~3 and Xiaomi-Lens miss parts of the prompted objects, and UniGeoSeg returns a large mask at the bottom that extends far beyond the prompted object. SenseNova-Vision does not follow the prompts and instead parses the whole scene into classes such as road, handrail and billboard. No SIOR-T interactive request met the selection rule.

\paragraph{Instance segmentation.} \Cref{fig:app:instance} illustrates category-based search and instance separation across the image. The iSAID examples show tightly parked aircraft in panel~(a) and adjacent courts beside a track field in panel~(b). In the latter, the prediction separates the courts but divides the track and infield into regions where the reference shows a single footprint. SIOR-T panel~(c) shows an isolated ship with a small protrusion in the predicted outline. SIOR-T panel~(d) shows five nearby storage tanks with separate masks.

\paragraph{Instance comparison.} In the iSAID row of \cref{fig:app:multi-instance}, five piers form five \emph{harbor} instances, and GeoBanana returns all five as separate harbor masks. SAM~3 finds two piers, and LISAt merges the piers into one mask. WeVisOne-VL and SenseNova-Vision localize the piers but label them as \emph{bridge}, so none of their masks match, and Xiaomi-Lens covers the water with one large mask. The SIOR-T reference annotates only the running track of a ground track field, together with two small vehicles. GeoBanana returns the track ring and both vehicles. SAM~3, WeVisOne-VL and Xiaomi-Lens add infield masks with classes such as golf field or stadium, and SegEarth-R1, UniGeoSeg and SenseNova-Vision return a filled oval instead of the ring.

\subsection{Relative Depth Estimation}
\label{app:predictions:depth}

  Relative depth estimation takes an image and a depth instruction and returns an aligned 8-bit grayscale image of within-image normalized inverse depth. \Cref{fig:app:relative_height} shows how this output represents depth gradients and boundaries in four DDOS examples. Panel~(a) shows the bright near terrace against the darker house and trees. Panel~(b) retains transitions across roof planes and the projecting dormer. Panel~(c) distinguishes the roadside car and hedge from the farther houses. Panel~(d) shows a gradual change across the sports field and a sharper boundary at the adjacent tree line.

\subsection{Visual Grounding}
\label{app:predictions:grounding}

  Visual grounding takes an image and a referring expression and returns a box as four normalized coordinates in text. The four VRSBench examples in \cref{fig:app:grounding} show how spatial language selects targets with different extents. Panel~(a) localizes a bridge that reaches the lower image boundary. Panel~(b) uses the edge of a parking lot to select a small vehicle among several parked cars. Panel~(c) uses the water's upper edge to locate a long ship that reaches the frame boundary. Panel~(d) selects one small aircraft from several on the apron.

\begin{table*}[t]
\centering
\caption{\textbf{Spatial coverage diagnostics.} Values are percentages of the canvas, except contested foreground, which is a percentage of the predicted foreground union. Coverage uses the full evaluation pair; overlap uses the 100-request subset.}
\label{tab:app:semantic_coverage}
\small
\begin{tabular*}{\textwidth}{@{\extracolsep{\fill}}lrrrr@{}}
\toprule
 & DeepGlobe & LoveDA & UAVid & VDD \\
\midrule
SegEarth-R1: mean category-mask area & 1.2 & 1.7 & 2.7 & 2.7 \\
SegEarth-R1: composed foreground & 3.4 & 3.7 & 6.1 & 5.7 \\
SegEarth-R1: contested foreground & 55.8 & 68.8 & 72.9 & 76.3 \\
UniGeoSeg: composed foreground & 39.3 & 17.1 & 50.9 & 36.3 \\
GeoBanana: composed foreground & 99.2 & 97.6 & 100.0 & 99.8 \\
\bottomrule
\end{tabular*}
\end{table*}

\subsection{Grounded Caption Generation}
\label{app:predictions:gcg}

  Grounded caption generation takes an image and a request for a grounded description and returns a caption with phrase-to-color links and an aligned mask image. The four GeoPixelD examples in \cref{fig:app:gcg} illustrate how the links connect scene descriptions to individual regions. Panel~(a) grounds an elongated pier and nearby small boats. Panel~(b) grounds the courts separately and links a single phrase to a group of parked vehicles. Panel~(c) grounds aircraft and smaller apron objects in a single caption, including an aircraft at the image edge. Panel~(d) links an aircraft and neighboring storage tanks to masks with distinct silhouettes.

\subsection{Visual Grounded Detection}
\label{app:predictions:vgd}

  Visual grounded detection takes an image and an instruction with exemplar points or boxes. The exemplars specify categories visually, and the output is an aligned RGB map with a legend indexing each detected instance of those categories. The four SIOR-T examples in \cref{fig:app:vgd} show how the search extends beyond the cues. In panel~(a), three boxed baseball fields lead to four masks. In panel~(b), a single point on one ship leads to two ship masks, with a thin extension on the lower prediction. Panel~(c) uses both tennis and basketball court exemplars and returns masks for both categories. Panel~(d) uses boxes on three vehicles and also recovers a fourth vehicle along the road.

\section{Interpreting Segmentation Comparisons}
\label{app:segmentation-comparisons}

\subsection{Low Scores Under the Evaluation Protocol}
\label{app:low-segmentation-scores}

We audit stored predictions for output-format errors, incomplete coverage, instance merging, and category confusion. The audit includes the cap-1{,}000 comparisons, Xiaomi-Lens's 100-request subsets, and a separate 392-request SenseNova-Vision detection run. No predictions were regenerated; empty or undecodable responses remain scored misses.

\begin{table*}[t]
\centering
\caption{\textbf{FineGrip recognition diagnostics.} All rows except Xiaomi-Lens use the same 4{,}756 ground-truth thing segments. Xiaomi-Lens uses 100 requests with 478 thing segments, so its raw count is not directly comparable. False-positive classes are averaged per request.}
\label{tab:app:finegrip_diagnostics}
\small
\begin{tabular*}{\textwidth}{@{\extracolsep{\fill}}lrrr@{}}
\toprule
Model & Matched things & GT things & False-positive classes \\
\midrule
SAM 3 & 188 & 4{,}756 & 6.20 \\
Xiaomi-Lens (100 requests) & 11 & 478 & 13.60 \\
WeVisOne-VL & 214 & 4{,}756 & 18.35 \\
LISAt & 15 & 4{,}756 & 13.87 \\
SegEarth-R1 & 40 & 4{,}756 & 8.93 \\
UniGeoSeg & 5 & 4{,}756 & 2.81 \\
SenseNova-Vision & 201 & 4{,}756 & 2.73 \\
GeoBanana & 3{,}348 & 4{,}756 & 0.45 \\
\bottomrule
\end{tabular*}
\end{table*}

\paragraph{Diagnostic measures.}
An empty query returns no mask through the adapter, whereas an empty decoded output contains no usable prediction after composition and parsing. We report segments per predicted class to detect instance merging, class precision as the fraction of predicted classes present in the ground truth, and foreground coverage as the fraction of canvas pixels assigned a class. Contested foreground denotes pixels claimed by at least two category queries, divided by the union of their masks. Request-level fractions are averaged over requests. The overlap analysis uses the 100-request subset; other statistics use each model's reported evaluation population unless stated otherwise.

\paragraph{Empty predictions from SAM~3.}
At the released threshold of 0.5, SAM~3 returns no mask for 985 of 1{,}000 EarthReason expressions and for 93.9\% and 92.2\% of category queries on iSAID and SIOR-T. These thresholded misses limit recall; lower thresholds were not evaluated.

\paragraph{Instance merging and absent categories.}
LISAt, SegEarth-R1, and UniGeoSeg produce one segment per predicted class under our adapters, versus 18.61 ground-truth instances per class on iSAID and 1.98 on SIOR-T. GeoBanana predicts 19.71 and 1.89, respectively. Without component splitting, each merged mask can match at most one instance, limiting AP and RQ. SegEarth-R1 and UniGeoSeg also return masks for absent-category queries: SegEarth-R1 predicts 5.50 classes per SIOR-T request versus 1.41 in the ground truth. Xiaomi-Lens likewise returns no empty category queries and produces 1.08--1.14 segments per class on its 100-request subsets.

\paragraph{Coverage of scene-wide categories.}
\Cref{tab:app:semantic_coverage} shows that composing category masks leaves substantial areas unassigned for SegEarth-R1 and UniGeoSeg. Only 5--25\% of UniGeoSeg's predicted foreground is contested by multiple queries, so overlap resolution alone does not account for its low coverage. SegEarth-R1's referring masks also occupy only 1.8\% and 2.9\% of the canvas on UAVid-RIS and VDD-RIS, versus ground-truth fractions of 22.7\% and 31.5\%.

\paragraph{Output-format failures in the initialization.}
SenseNova-Vision answers 884 of 896 SIOR-T and 218 of 219 RIS-LAD referring requests with textual boxes and no color declaration. Mask parse rates are 1.3\% and 0.5\%, versus 100\% for GeoBanana. Another 580 of 1{,}000 NWPU-Refer responses lack a legend. In the separate 392-request detection diagnostic, 269 responses contain only textual boxes; recall is 9.97\% despite 75.98\% precision. This diagnostic is distinct from the 30-request baseline row in \cref{tab:depth_grounding_tasks}. These failures concern response format as well as mask accuracy.

\paragraph{Fine-grained recognition on FineGrip.}
\Cref{tab:app:finegrip_diagnostics} reports matched aircraft and false-positive categories. WeVisOne-VL matches 214 of 4{,}756 thing segments but 1{,}204 of 2{,}942 stuff segments, indicating difficulty with fine-grained aircraft categories alongside geometry and instance separation. SenseNova-Vision declares 3{,}018 of 7{,}516 labels outside the requested vocabulary. These diagnostics describe checkpoint behavior under per-category querying, without isolating architectural causes.

\paragraph{Protocol effects.}
Each vocabulary category is queried independently, without connected-component splitting. Overlaps use the highest alpha value, with binary-mask ties resolved by vocabulary order. SIOR-T instance AP uses color purity as confidence; exact-palette ties follow declaration order. Alternative thresholds, prompts, component splitting, and native confidence scores were not evaluated.

\paragraph{Reproducibility and scope.}
The \href{https://github.com/Urban-Visual-Intelligence-PKU/GeoBanana/tree/main/geobanana/eval/zeroshot/analysis}{analysis scripts} operate on stored outputs; the \href{https://github.com/Urban-Visual-Intelligence-PKU/GeoBanana/blob/main/docs/eval/rs_mllm_baselines/record_rs_mllm_baselines.md}{evaluation record} provides inputs, commands, and checksums. Statistics are point estimates, and windows from the same parent image are not independent.

\subsection{Training-Data Overlap}
\label{app:training-overlap}

For each model, we mark all metrics for a task and source with the same symbol. A $\dagger$ indicates documented or inferred exposure to images from the evaluated split. A $\ddagger$ indicates documented training on a separate split of the same source. Unmarked cells have no documented overlap. The audit traces image provenance from papers and release documentation. Exact image matches and reuse of evaluation masks and instructions remain unverified.

\paragraph{SIOR-T.}
SIOR-T uses DIOR test imagery from SIOR~\cite{wang2023samrs,ouGeoPixMultimodalLarge2025}. DIOR-RSVG repartitions DIOR images without preserving the original split, so its training set can include images from the DIOR test split~\cite{zhan2023rsvg}. LISAt uses the 9{,}466 DIOR-RSVG training images in PreGRES~\cite{quenum2025lisat}. The SegEarth-R1 checkpoint used here was trained on RRSIS-D, which derives its masks from RSVGD images~\cite{li2025segearthr1,liu2024rmsin}. GeoSeg-1M includes all 23{,}463 DIOR images, and the UniGeoSeg checkpoint used here has no documented DIOR exclusion~\cite{niUniGeoSeg2026}. We mark the evaluated SIOR-T cells of these three models with $\dagger$.

\paragraph{Other sources.}
UniGeoSeg's training data include DOTA-v1 imagery, the source of iSAID images, and RemoteSAM-270K also includes iSAID~\cite{niUniGeoSeg2026,zamir2019isaid}. GeoSeg-1M includes all 803 labeled DeepGlobe images, from which the held-out DeepGlobe evaluation images were selected. We mark both sources with $\dagger$. The LoveDA entries in GeoSeg-1M and RemoteSAM-270K do not specify which splits were used, so we conservatively mark LoveDA with $\dagger$. On EarthReason, UniGeoSeg documents use of the training split and we evaluate on a separate split, which we mark with $\ddagger$~\cite{niUniGeoSeg2026}.

\subsection{Evaluation Protocol}
\label{app:evaluation-protocol}

\paragraph{Segmentation.}
We sample up to 1{,}000 validation requests per task and source with seed 42 and use all available requests for smaller populations. Xiaomi-Lens uses 100 requests per task and source. Bold marks the highest reported values in the segmentation tables. We select the GeoBanana-CategoryRL checkpoint using 128 validation requests per semantic source.

\paragraph{Depth and grounding.}
On DDOS and GeoPixelD, SenseNova-Vision and GeoBanana each use the same 1{,}000 requests per dataset. The two GeoPixelD runs use the same inference backend and scorer. On VRSBench, GeoBanana uses 1{,}000 requests. We quote GeoChat's results on the full VRSBench evaluation split and GeoPixel's results on its published GeoPixelD split~\cite{li2024vrsbench,shabbirGeoPixelPixelGrounding2025}. For SIOR-T visual grounded detection, the SenseNova-Vision and Xiaomi-Lens rows use the same 30 development requests, and the GeoBanana row uses all 392 validation requests.

\end{document}